\AtBeginDocument{%
  }
\documentclass[sigconf]{acmart}

\usepackage{multirow}
\usepackage{balance}
\usepackage{colortbl}
\AtBeginDocument{%
}

\copyrightyear{2026}
\acmYear{2026}
\setcopyright{cc}
\setcctype{by}

\acmConference[MM '26]
{Proceedings of the 34th ACM International Conference on Multimedia}
{November 10--14, 2026}
{Rio de Janeiro, Brazil}

\acmBooktitle{Proceedings of the 34th ACM International Conference on
	Multimedia (MM '26), November 10--14, 2026, Rio de Janeiro, Brazil}

\acmISBN{979-8-4007-2213-4/2026/11}
\acmDOI{10.1145/3767308.3835662}

\begin{document}
\title{SARNet: Rethinking Correspondence Granularity for Cross-Domain Few-Shot Segmentation}

\author{Chunlin Wen}
\affiliation{%
 \department{School of Computer Science and Engineering}
  \institution{Southeast University}
  \city{Nanjing}
  \state{Jiangsu}
  \country{China}
}
\email{230249731@seu.edu.cn}

\author{Tao Zhang}
\affiliation{%
	\department{School of Cyber Science and Engineering}
	\institution{Southeast University}
	\city{Nanjing}
	\state{Jiangsu}
	\country{China}
}
\email{230258674@seu.edu.cn}

\author{Yu Zhang}
\authornote{Corresponding author.}
\affiliation{%
	 \department{School of Computer Science and Engineering}
	\institution{Southeast University}
	\city{Nanjing}
	\state{Jiangsu}
	\country{China}
}
\email{zhang\_yu@seu.edu.cn}

\author{Hongyuan Zhu}
\affiliation{%
	\institution{Institute for Infocomm Research, A*STAR}
	\country{Singapore}
}
\email{hongyuanzhu.cn@gmail.com}

\author{Siya Mi}
\affiliation{%
	\department{School of Cyber Science and Engineering}
	\institution{Southeast University}
	\city{Nanjing}
	\state{Jiangsu}
	\country{China}
}
\additionalaffiliation{%
State Key Laboratory of Digital Sensing and Processing IC Technology,
Purple Mountain Laboratories}
\email{siyami@seu.edu.cn}

\author{Xiu-Shen Wei}
\affiliation{%
	\department{School of Computer Science and Engineering}
	\institution{Southeast University}
	\city{Nanjing}
	\state{Jiangsu}
	\country{China}
}
\additionalaffiliation{%
  School of Intelligence Science and Engineering,
Key Laboratory of New Generation Artificial Intelligence
Technology and Its Interdisciplinary Applications, Southeast University
}
\email{weixs.gm@gmail.com}

\author{Qingyong Hu}
\affiliation{%
	\institution{Intelligent Game and Decision Lab}
	\city{Beijing}
	\country{China}
}
\email{huqingyong15@outlook.com}

\renewcommand{\shortauthors}{Chunlin Wen et al.}

\begin{abstract}
Cross-Domain Few-Shot Segmentation (CD-FSS) transfers segmentation knowledge learned from large-scale source domains to target domains with only a few annotated samples. 
However, most previous methods primarily focus on adapting or generalizing source-trained features to target domains. 
We argue that focusing solely on feature generalization is insufficient; an important but overlooked factor lies in cross-domain support-query correspondence, specifically in its granularity selection.
From this perspective, we revisit CD-FSS and identify two critical limitations: (i) modeling correspondence at the coarse image-level granularity is prone to source-domain bias, and (ii) establishing correspondence at the fine-grained fragment-level introduces semantic ambiguity and local noise due to over-segmentation.
Motivated by these insights, we advocate a shift toward semantic-level correspondence modeling, where semantically consistent regions provide more stable and accurate cross-domain correspondence than alternative granularities.
Building on this paradigm, we propose a Semantic-aware Aggregation and Refinement Network (SARNet) with two components: a Semantic-level Mask Aggregation Module (SMAM) that aggregates consistent and discriminative semantic cues into domain-general semantic masks, and a Semantic-level Feature Refinement Module (SFRM) that captures semantic global context and inter-region relationships for domain robustness. 
By establishing more generalizable and stable semantic-level
correspondences, SARNet achieves state-of-the-art performance on four
cross-domain benchmarks.
\end{abstract}






\maketitle


\section{Introduction}
\label{sec:intro}
\begin{figure}[tp]
	\centering
    {\includegraphics[width=3.3in]{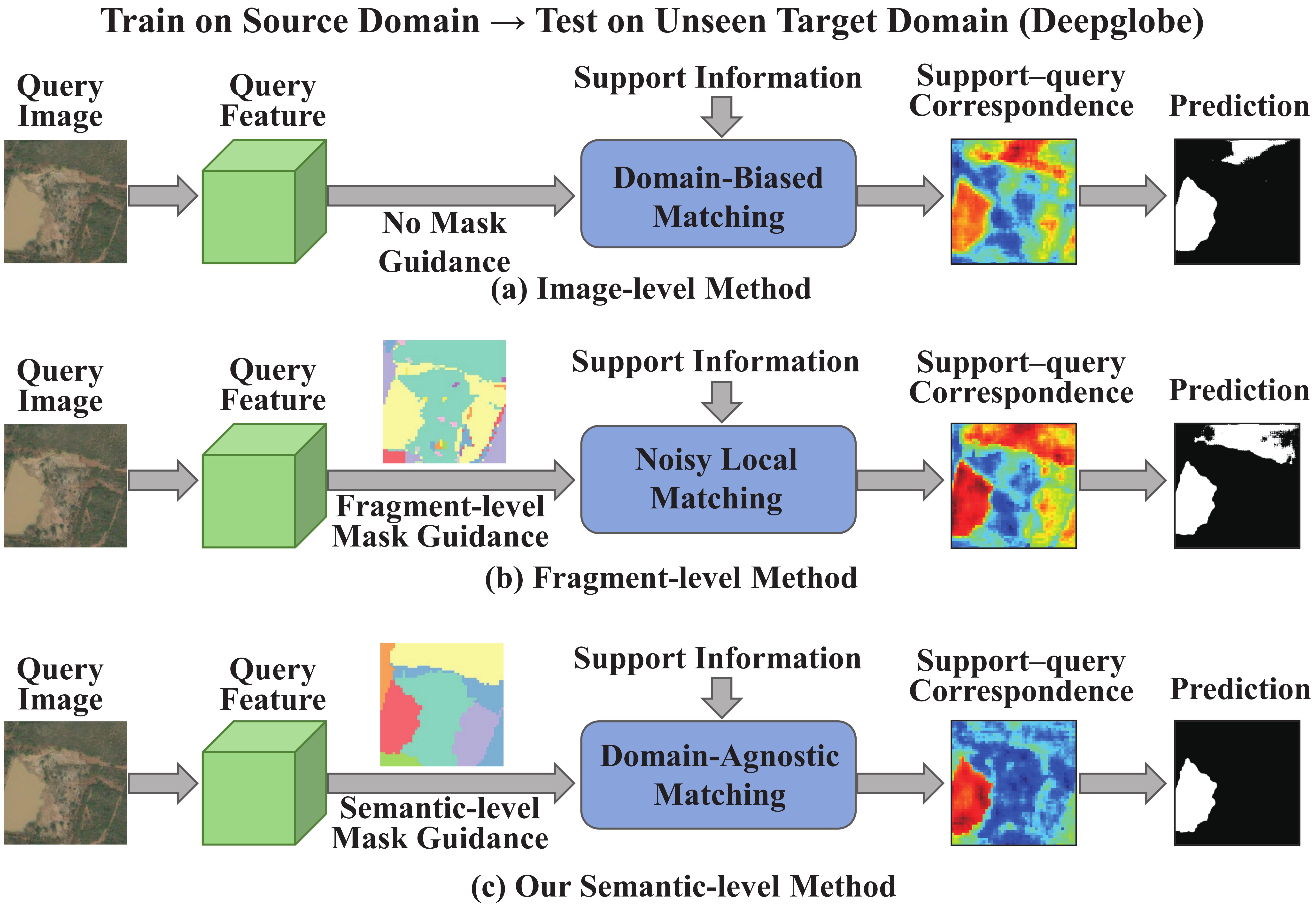}}
	\vspace{-5pt}
	\caption{Comparison of correspondence modeling at different granularities in CD-FSS.
		(a) Image-level Method: Pre-trained features cause severe domain bias, where non-target background regions are activated more intensely than the target object itself (e.g., the bright top area in the correspondence map).
		(b) Fragment-level Method: Relying on over-segmented masks results in noisy and ambiguous local matching, exhibiting equally bright responses in both target and non-target areas.
		(c) Our Semantic-level Method: By aggregating and refining semantic knowledge, our method suppresses domain-specific noise, concentrating the highest affinity exclusively on the target object for accurate prediction.}
	\vspace{-10pt}
	\label{fig1}
\end{figure}

\hspace{1em} Semantic segmentation~\cite{7298965,7803544,ronneberger2015u,7913730,E250456,E250245} has witnessed remarkable advances in recent years, primarily driven by the availability of large-scale annotated datasets~\cite{everingham2010pascal,lin2014microsoft}. However, constructing such datasets demands significant manual effort and considerable resources. Moreover, traditional segmentation models often have limited generalization to novel classes. Under such circumstances, few-shot segmentation (FSS) \cite{shaban2017one} has been extensively studied as a solution, aiming to segment novel query objects with a few support images in the same data domain. 
However, existing FSS methods \cite{snell2017prototypical, wen2024dual, min2021hypercorrelation,hong2022cost} still suffer from severe performance degradation when transferred to unseen target domains, especially under large shifts between source and target domains.
To overcome this limitation, the task of cross-domain few-shot segmentation (CD-FSS) \cite{lei2022cross} has been introduced to adapt source-domain-trained models to target domains with only a few labeled samples. 

The core challenge in CD-FSS is to establish generalizable and stable support–query correspondence across domains, since correspondence errors are easily amplified under scarce supervision and cross domain.
Most existing CD-FSS approaches built on ImageNet-pretrained backbones improve cross-domain performance through feature adaptation \cite{tongadapter,herzog2024adapt,su2024domain,tong2024lightweight} or by designing stronger cross-matching mechanisms \cite{nie2024cross, tongself, li2025dual}.
However, from a granularity viewpoint, these methods inherently perform image-level correspondence modeling. By constructing correspondences directly on coarse, classification-pretrained features, they suffer from severe source-domain bias. As illustrated in Fig. \ref{fig1}(a), such coarse matching is easily dominated by domain-specific cues, often falsely activating irrelevant background regions more intensely than the target objects themselves.
In contrast, recent SAM-based CD-FSS methods \cite{peng2025sam,li2024mask}  incorporate SAM masks \cite{kirillov2023segment} to introduce generalizable segmentation priors, but the correspondence granularity can become overly fine. Due to SAM’s over-segmentation \cite{Zhang_2025_ICCV,10707661,chen2025samcp}, index-guided processing \cite{peng2025sam,li2024mask} may decompose features into excessive fragments, and correspondence established at this fragment-level granularity tends to introduce noisy local cues and ambiguous matches. As shown in Fig. \ref{fig1}(b), both target and non-target regions can exhibit similarly high responses, leading to unstable and poorly generalizable correspondences across domains.

\begin{figure}[tp]
	 \centering
	\includegraphics[width=\linewidth]{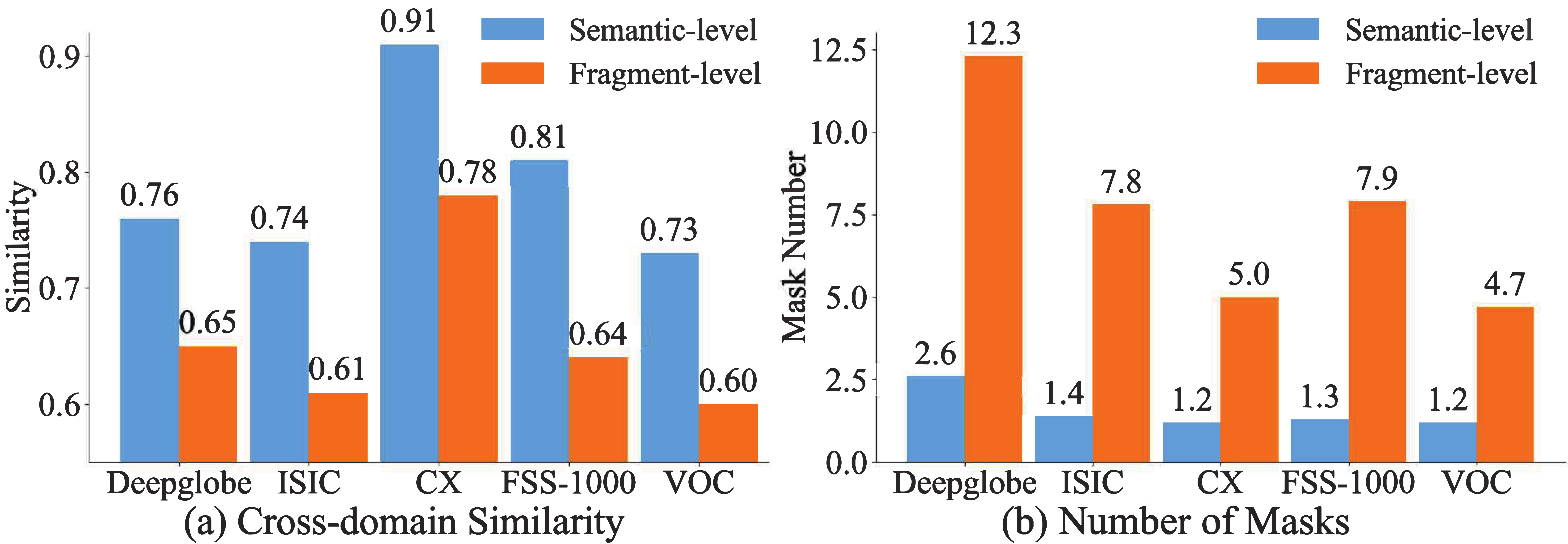}
	\vspace{-20pt}
	\caption{Quantitative comparison of correspondence granularities across five datasets.
		(a) Cross-domain cosine similarity between support prototypes and query features. 
		(b) Average number of masks per semantic category.
	Fragment-level representations are over-segmented and domain-sensitive, whereas semantic-level aggregation reduces mask redundancy and yields higher cross-domain similarity.}
	\label{fig2}
	\vspace{-10pt}
\end{figure}
These observations suggest that robust CD-FSS is not solely a feature transferability problem, but also a correspondence granularity selection problem: correspondence that is too coarse (image-level) is prone to bias, whereas overly fine correspondence (fragment-level) is susceptible to fragmentation noise. 
To address this dilemma, we adopt semantic-level correspondence modeling as a more suitable granularity.
We provide quantitative evidence for this granularity selection in Fig. \ref{fig2} from two complementary perspectives: cross-domain prototype–feature similarity (Fig. \ref{fig2}(a)) and mask number per category (Fig. \ref{fig2}(b)). At the fragment granularity, a category is decomposed into many patches (e.g., 12.3 masks on DeepGlobe), indicating over-fragmentation and redundant local cues, which are associated with lower cross-domain similarity. In contrast, semantic-level aggregation merges redundant fragments into fewer, semantically coherent regions, reducing mask redundancy and yielding consistently higher similarity across datasets. This trend is further aligned with the more target-focused correspondence visualizations in Fig. \ref{fig1}(c). Specifically, higher cross-domain similarity between support prototypes and query foreground features, combined with lower similarity to background, indicates that semantic-level prototypes are both more domain-invariant and more discriminative.

Motivated by the above analysis, we advocate semantic-level correspondence modeling and propose a Semantic-aware Aggregation and Refinement Network (SARNet). SARNet comprises two components: (i) a Semantic-level Mask Aggregation Module (SMAM) that aggregates consistent and discriminative cues from initial masks into domain-general semantic masks to alleviate over-fragmentation, and (ii) a Semantic-level Feature Refinement Module (SFRM) that refines semantic-level prototypes by modeling global semantic context and inter-region relationships, producing representations more robust to domain shift. Operating at the semantic granularity, SARNet establishes more generalizable and stable support–query correspondences for CD-FSS.

Our contributions of this paper are concluded as follows:
\begin{itemize}
	\item{We revisit CD-FSS from the correspondence granularity selection perspective, showing that semantic-level modeling yields more stable and transferable support–query correspondence in CD-FSS.}
	\item{We propose a Semantic-aware Aggregation and Refinement Network (SARNet), which aggregates domain-general consistent cues and refines them by capturing domain-invariant global context at the semantic level.}
	\item{Extensive experiments show that SARNet achieves the state-of-the-art performance on CD-FSS scenarios.}
\end{itemize}

\section{Related Work}
\label{sec:related}
\subsection{Few-shot Segmentation}
\hspace{1em} Few-shot semantic segmentation (FSS) \cite{shaban2017one}, an important task in machine learning and computer vision~\cite{yang2024credit, yang2026tar}, aims to segment objects of novel categories in query images given only a few annotated support samples. Existing methods can be broadly divided into two paradigms: prototypical learning \cite{snell2017prototypical, wen2024dual, zhang2019canet, ijcai2022p143} and affinity learning \cite{min2021hypercorrelation,hong2022cost,zhang2019pyramid,shi2022dense}. Prototypical learning methods typically generate either a single prototype \cite{snell2017prototypical, Lang_2022_CVPR, zhang2019canet, tian2020prior} or multiple prototypes \cite{li2021adaptive, Wen_2025_ICCV, liu2022dynamic, ijcai2022p143} for dense prediction. Moreover, to enhance prototype quality, various extension methods have been proposed, including holistic prototype activation \cite{cheng2022holistic}, frequency prototype generation \cite{wen2024dual}, self-support prototype learning \cite{fan2022self}, and intermediate prototype mining \cite{liu2022intermediate}. In contrast, affinity learning methods \cite{zhang2019pyramid} focus on constructing the dense correspondence between query and support features to exploit spatial information more effectively. They typically apply graph attention \cite{zhang2019pyramid}, 4D convolutions \cite{min2021hypercorrelation,hong2022cost}, Transformers \cite{peng2023hierarchical,zhang2021few,shi2022dense}, or Mamba \cite{xu2024hybrid} for correspondence modeling. 
However, traditional FSS methods often generalize poorly across domains due to substantial domain shifts. This work addresses this limitation in a cross-domain setting.
\subsection{Cross-domain Few-shot Segmentation}
\hspace{1em} Cross-domain Few-shot Segmentation (CD-FSS) \cite{lei2022cross} extends the traditional FSS setting by transferring source-domain trained models to unseen target domains with limited annotations. PATNet \cite{lei2022cross} is a pioneering work that maps domain-specific features into a domain-invariant space. Since then, subsequent methods have primarily focused on enhancing cross-domain representation generalization \cite{tongadapter,herzog2024adapt,su2024domain,kong2024dual,tong2024lightweight,liu2025devil} or support–query correspondence modeling \cite{nie2024cross,tongself,chen2024cross,huang2023restnet} to improve model performance. For representation generalization, these methods typically learn lightweight adaptors to capture domain-specific characteristics \cite{tongadapter,herzog2024adapt} or synthesize diverse domains by rectifying data distributions to mitigate domain shifts \cite{su2024domain,kong2024dual,tong2024lightweight,liu2025devil,li2025dual}. For correspondence modeling, they generally apply the bi-directional prediction \cite{nie2024cross} or disentangle and re-compose feature components \cite{tongself} for more effective cross-matching. 
However, prior studies largely overlook the critical role of correspondence granularity. Consequently, many existing approaches, even when equipped with feature generalization or improved correspondence modeling, still construct support--query correspondence primarily on coarse backbone features. 
This effectively aligns with an image-level granularity and can be sensitive to source-domain statistics under large domain shifts. 
More recently, GPRN~\cite{peng2025sam} introduces SAM priors for cross-domain transfer; yet due to SAM over-segmentation, this mask-driven processing often operates at an overly fine fragment-level granularity, introducing redundant fragments and noisy local correspondences.
In contrast, our method revisits CD-FSS from a correspondence granularity selection perspective and performs correspondence modeling at the semantic level: we aggregate fragmented cues into semantically coherent regions and further refine them with contextual relationships, yielding more transferable and stable support--query correspondences across domains.

\section{Method}
\label{sec:method}
\subsection{Task Definition}
\hspace{1em}Following prior works \cite{lei2022cross, nie2024cross, peng2025sam}, we adopt the standard cross-domain few-shot semantic segmentation (CD-FSS) setting. Specifically, there exists a source domain ${D}_{s} = \{x_s, y_s\}$ and a target domain ${D}_{t} = \{x_t, y_t\}$, where $x$ denotes the input data distribution and $y$ denotes the label space. Moreover, ${D}_{s}$ and ${D}_{t}$ have distinct input distributions ($x_s \neq x_t$) and disjoint label spaces ($y_s \cap y_t = \varnothing$). We construct the training set ${D}_{train}$ from ${D}_{s}$ and the testing set ${D}_{test}$ from ${D}_{t}$. Within the meta-learning paradigm \cite{lei2022cross}, we adopt an episodic training strategy. For a $K$-shot segmentation task, each episode comprises a query set ${Q} = \{I^q, M^q\}$ and a support set ${S}=\lbrace{I}_{k}^{s},{M}_{k}^{s}\rbrace^{K}_{k=1}$, where $I \in \mathbb{R}^{H \times W \times 3}$ and ${M}\in\lbrace0,1\rbrace^{{H}\times{W}}$ denote the input image and the corresponding binary mask, respectively. During training, the model is optimized on the source domain ${D_s}$ through iterative episodic sampling from ${D_{train}}$. In the testing phase, the model is evaluated on the novel target domain ${D}_{t}$.
\subsection{Overview}
\begin{figure*}[tp]
	\centering
\includegraphics[width=0.98\linewidth]{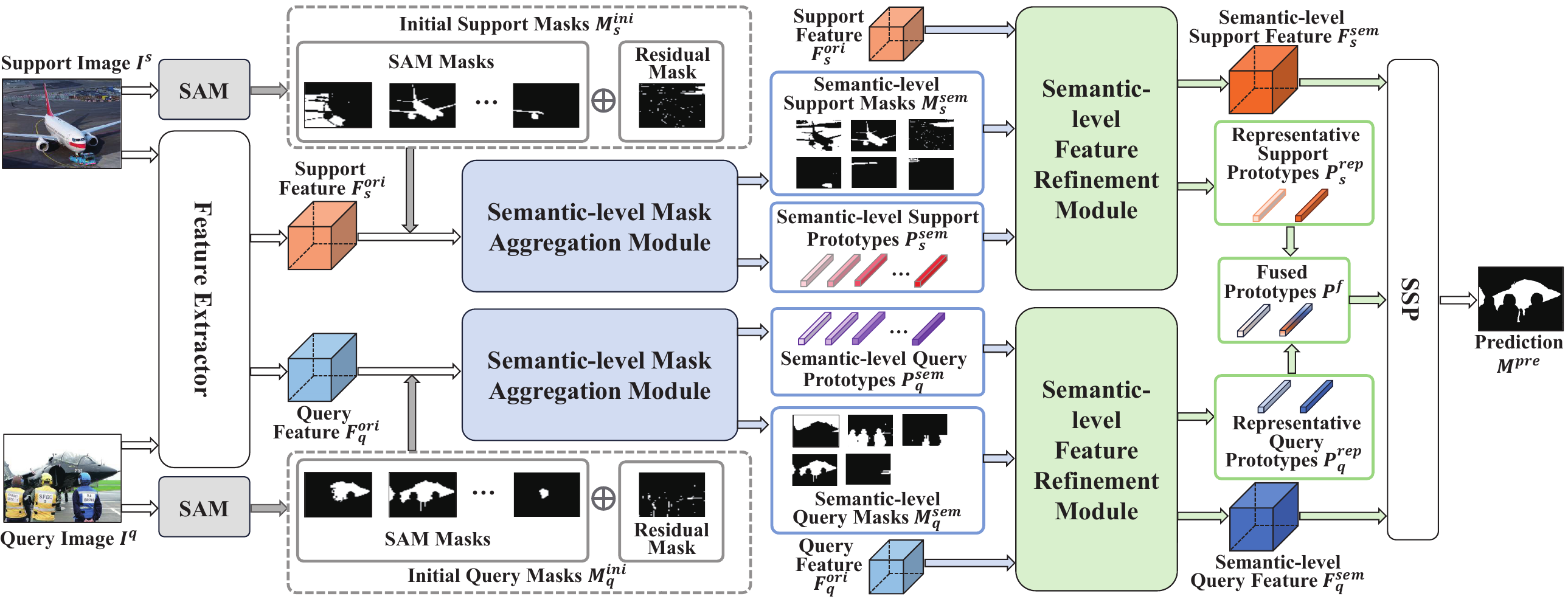}
	\vspace{-5pt}
	\caption{Overall architecture of our proposed SARNet. After extracting features ${F}^{ori}$ and constructing initial masks $M^{ini}$, the Semantic-level Mask Aggregation Module (SMAM) (blue) first aggregates semantically consistent regions to form domain-general semantic-level masks $M^{sem}$ and semantic-level prototypes $P^{sem}$. Then, semantic-level feature $F^{sem}$ and representative prototypes $P^{rep}$ are generated by refining $P^{sem}$  to enhance the domain robustness in the Semantic-level Feature Refinement Module (SFRM) (green). Finally, $F^{sem}$ and fused prototypes $P^{f}$ are fed into SSP for the final query prediction $M^{pre}$.}
	\label{fig3}
\end{figure*}
\begin{table}
	\belowrulesep=0pt
	\aboverulesep=0pt
	\centering \scriptsize
	\setlength{\tabcolsep}{3pt}
	\renewcommand{\arraystretch}{1.2}
	\caption{Quantitative analysis of regions uncovered by SAM. "Uncovered" refers to the percentage of image regions not covered by SAM masks. These uncovered regions are captured by the residual mask. "Target Uncov." refers to the percentage of target-related content within these uncovered regions.}
	\vspace{-8pt}
	\begin{tabular}{l|c|c|c|c|c|c}
		\toprule
		\multicolumn{1}{r|}{} & \multicolumn{1}{c|}{VOC} & \multicolumn{1}{c|}{FSS-1000} & \multicolumn{1}{c|}{ISIC} & \multicolumn{1}{c|}{Chest X-ray} & \multicolumn{1}{c|}{Deepglobe} & \multicolumn{1}{c}{Overall}\\
		\midrule
		Uncovered (\%)  & 8.0 		&4.9		&2.8		&1.7		 &10.7&8.4 \\
		Target Uncovered. (\%) & 24.9		&17.1		&10.3		&1.4		&45.5& 32.7\\
		\bottomrule
	\end{tabular}
	\vspace{-5pt}
	\label{tab1}
\end{table}

\textbf{Motivation.}\hspace{0.5em}
In CD-FSS, robust segmentation depends not only on transferring features across domains, but also on constructing stable support--query correspondences under source-to-target domain shift. 
Most existing methods~\cite{tongadapter,su2024domain,kong2024dual} build correspondences on coarse backbone features, which effectively aligns with an image-level granularity and can be biased toward source-domain statistics (Fig. \ref{fig1}(a)). 
More recently, SAM-based approaches~\cite{peng2025sam} inject mask priors to guide matching; however, SAM over-segmentation often pushes correspondence modeling to an overly fine fragment-level granularity, introducing noisy and locally unstable correspondences (Fig. \ref{fig1}(b)). 
This reveals a granularity dilemma: overly coarse correspondence is prone to bias, whereas overly fine correspondence is susceptible to fragmentation noise. 
Supported by our quantitative evidence (Fig. \ref{fig2}), we adopt semantic-level correspondence modeling as a more suitable granularity and propose the Semantic-aware Aggregation and Refinement Network (SARNet). 
SARNet aggregates fragmented SAM cues into semantically coherent regions and refines them with contextual relationships, yielding more transferable and stable correspondences across domains.
\\\textbf{Architecture.} \hspace{0.5em}As shown in Fig. \ref{fig3}, SARNet consists of two main modules: the Semantic-level Mask Aggregation Module (SMAM) and the Semantic-level Feature Refinement Module (SFRM). Specifically, given the image (${I^s}$ or ${I^q}$), we first follow previous works \cite{nie2024cross,peng2025sam,li2025dual} to extract original features ${F}^{ori}$ with the pre-trained backbone. 
Then, we infuse domain-agnostic semantic-level knowledge into the original features through SMAM and SFRM.
Previous works~\cite{peng2025sam, li2024mask} directly utilize the vanilla outputs of SAM~\cite{kirillov2023segment} for image analysis.
However, the Automatic Mask Generation (AMG) module of SAM does not guarantee full pixel coverage, leaving a portion of regions uncovered by any mask.
As shown in Table~\ref{tab1}, SAM leaves 8.4\% of pixels uncovered on average, and 32.7\% of this uncovered area is target-related, which may hinder comprehensive image understanding.
We define the residual mask $M^{res}\in\mathbb{R}^{H\times W \times 1}$ as the complement of the union of SAM masks:
\begin{equation}
	\label{eq:res_mask}
	M^{res} = 1 - \max_{m \in SAM(I)} m ,
\end{equation}
where $m$ denotes an AMG-predicted binary mask.
$M^{res}$ captures pixels not covered by any SAM mask, ensuring full coverage.
We then construct the initial masks $M^{ini}\in\mathbb{R}^{H\times W \times N}$ by concatenating SAM masks with the residual mask and sorting them by area:
\begin{equation}
	\label{eq:init_mask}
	M^{ini} = Sort\bigl(\, SAM(I) \oplus M^{res} \,\bigr),
\end{equation}
where $\oplus$ denotes channel-wise concatenation and $Sort(\cdot)$ sorts masks in descending order of pixel area.
 After that, those features and masks are fed into SMAM to construct domain-general semantic-level masks $M^{sem}$ and semantic-level prototypes ${P}^{sem}$. Guided by $M^{sem}$, SFRM further refines ${P}^{sem}$ to obtain semantic-level feature ${F}^{sem}$, and derives representative prototypes ${P}^{rep}$ to describe the target category and background region. Finally, the self-support prototype module (SSP) \cite{nie2024cross,fan2022self} predicts the final segmentation ${M}^{pre}$ based on ${F}^{sem}$ and fused prototypes ${P}^{f}$. By processing SAM cues at the semantic level, our model fully exploits the potential of SAM for CD-FSS. Compared to the previous representations, semantic-level representations exhibit significantly stronger domain invariance, enabling the model to establish generalizable and stable support–query correspondences for accurate cross-domain segmentation.
\subsection{ Semantic-level Mask Aggregation Module}
\begin{figure}[tp]
	\centering
\includegraphics[width=0.98\linewidth]{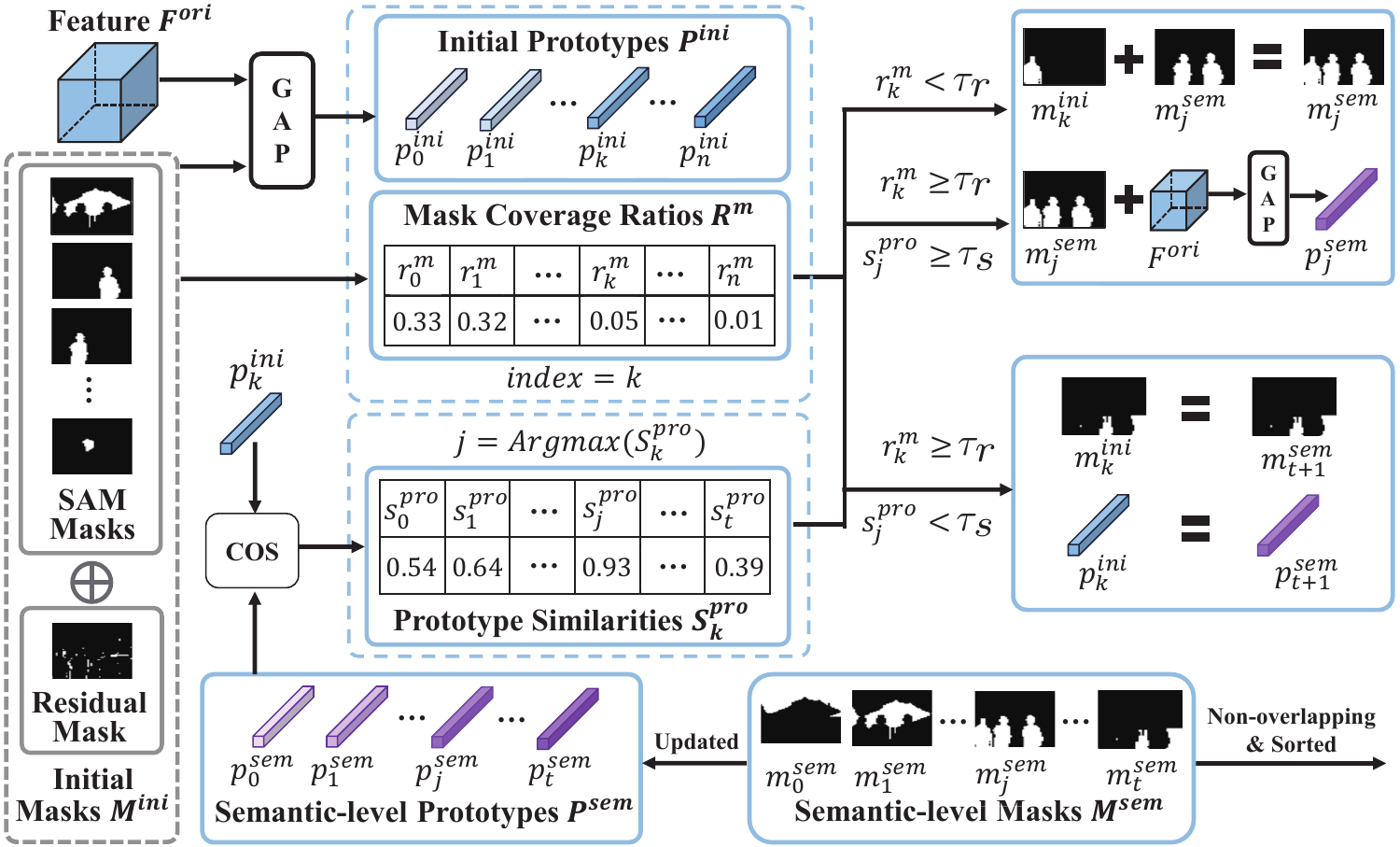}
	\caption{Illustration of the Semantic-level Mask Aggregation Module (SMAM).}
	\vspace{-20pt}
	\label{fig4}
\end{figure} 
\hspace{1em}From the correspondence granularity perspective, we propose the Semantic-level Mask Aggregation Module (SMAM), which aggregates semantically consistent and discriminative cues from initial masks ${M}^{ini}$ to generate domain-general semantic-level masks $M^{sem}$ and prototypes $P^{sem}$, as illustrated in Fig.~\ref{fig4}.
To this end, SMAM follows two principles: (1) highly similar masks are grouped into the same semantic region to strengthen semantic discriminability; (2) extremely small fragmented masks are merged into the most similar one to preserve semantic consistency. 
Therefore, we construct four collections, namely initial prototypes ${P}^{ini}$, mask coverage ratios ${R}^{m}$, semantic-level prototypes ${P}^{sem}$, and semantic-level masks ${M}^{sem}$, to support the above principles.
\\\textbf{Initial Prototypes.}\hspace{0.5em} To efficiently encode and store the representative features of each mask, we first apply the initial masks ${M}^{ini}$ to mask original features ${F}^{ori}\in\mathbb{R}^{{H}\times{W}\times{C}}$, then apply global average pooling (GAP) to compress the masked features into initial prototypes ${P}^{ini}\in\mathbb{R}^{{N}\times{C}}$:
\begin{equation}
	\setlength{\jot}{1pt}
	\label{deqn_ex2}
	\begin{aligned}
		P^{{ini}} &= GAP({F}^{ori}\odot{M}^{ini}), \\
		&={
			\big\{\frac{\sum_{i=1}^{H} \sum_{j=1}^{W}{F}^{ori}(i,j)\cdot{m}^{ini}_{n}(i,j)}{\sum_{i=1}^{H} \sum_{j=1}^{W}{m}^{ini}_{n}(i,j)}\big\}^{N}_{n=1}},
	\end{aligned}
\end{equation}
where the $\odot$ means element-wise multiplication.
\\\textbf{Mask Coverage Ratios.}\hspace{0.5em} For the identification of extremely small fragmented masks, we compute the per-mask Mask Coverage Ratio (MCR), forming the collection ${R}^{m}\in\mathbb{R}^{N}$:
\begin{equation}
	\label{deqn_ex3}
	\begin{aligned}
		R^{{m}} &= {MCR}({M}^{ini}) \\
		&= \Big\{ \frac{\sum_{i=1}^{H} \sum_{j=1}^{W} m^{ini}_n(i,j)}{H \cdot W} \Big\}_{n=1}^{N},
	\end{aligned}
\end{equation}
where $\frac{\sum_{i=1}^{H} \sum_{j=1}^{W} m^{ini}_n(i,j)}{H \cdot W}$ denotes the proportion of pixels covered by the $n$-th mask.
\\\textbf{Semantic-level Masks and Prototypes.}\hspace{0.5em} We further build semantic-level masks ${M}^{sem}\in\mathbb{R}^{T}$ and prototypes ${P}^{sem}\in\mathbb{R}^{T\times{C}}$ to store the generated masks and prototypes. During initialization, the collections are populated with the first mask from ${M}^{ini}$ and the first prototype from ${P}^{ini}$, respectively, as their starting elements. 
\\\textbf{Aggregation Principles.}\hspace{0.5em} After the four collections are constructed, we apply the above principles to aggregate ${M}^{ini}$ at the semantic level. Specifically, the prototype in ${P}^{ini}$ and the ratio in ${R}^{m}$ are traversed sequentially. At each iteration (i.e., the $(k\!+\!1)$-th step), we select the prototype ${p}^{ini}_{k}$ and its corresponding ratio ${r}^{m}_{k}$ from ${P}^{ini}$ and ${R}^{m}$, respectively. Based on ${p}^{ini}_{k}$ and ${P}^{sem}$, we compute prototype similarities ${S}^{pro}_{k}\in\mathbb{R}^{T}$ to determine the semantic category of ${p}^{ini}_{k}$ and the corresponding prototype index $j$: 
\begin{equation}
	\label{deqn_ex4}
	\begin{aligned}
		{S}^{pro}_{k} &= {COS}({p}^{ini}_{k}, {P}^{sem}), \\ 
		j &= Argmax({S}^{pro}_{k}),
	\end{aligned}
\end{equation}
where ${COS}(\cdot)$ denotes the cosine similarity and $Argmax(\cdot)$ returns the index of the maximum similarity in ${S}^{pro}_{k}$. Based on selected ${r}^{m}_{k}$ and ${s}^{pro}_{j}$, we start to aggregate ${m}^{ini}_{k}$:

If ${r}^{m}_{k}<{\tau}_{r}$, the mask ${m}^{ini}_{k}$ is regarded as an extremely small fragment. It is then forcibly aggregated with the most similar semantic-level mask ${m}^{sem}_{j}$:
\begin{equation}
	\label{deqn_ex5}
	{m}^{sem}_{j} = {m}^{sem}_{j} \vee {m}^{ini}_{k}, 
\end{equation}
where $\vee$ means the element-wise logical OR operation. After obtaining the updated mask ${m}^{sem}_{j}$, we update ${p}^{sem}_{j}$ by applying GAP to the original feature ${F}^{ori}$ masked with ${m}^{sem}_{j}$.

For ${r}^{m}_{k} \ge {\tau}_{r}$, two scenarios are considered depending on the highest similarity score ${s}^{pro}_{j}$:
\begin{itemize}
	\item If ${s}^{pro}_{j} \ge {\tau}_{s}$, the highly similar ${p}^{sem}_{j}$ and ${p}^{ini}_{k}$ are assigned to the same semantic category. Therefore, ${m}^{sem}_{j}$ and ${p}^{sem}_{j}$ are updated by using the same strategy as when ${r}^{m}_{k} < {\tau}_{r}$.
	\item Otherwise, when ${s}^{pro}_{j} < {\tau}_{s}$, the prototype ${p}^{ini}_{k}$ is regarded as a new semantic category ${p}^{sem}_{t+1}$. 
	Accordingly, the corresponding mask ${m}^{ini}_{k}$ and prototype ${p}^{ini}_{k}$ are added to ${M}^{sem}$ and ${P}^{sem}$ as ${m}^{sem}_{t+1}$ and ${p}^{sem}_{t+1}$.
\end{itemize}
where $\tau_r$ and $\tau_s$ are set to $0.01$ and $0.95$, respectively.
$\tau_r$ identifies extremely small fragments for forced merging, while $\tau_s$ determines whether a candidate is highly similar and should be merged into an existing semantic mask $m_j^{sem}$ (and its prototype $p_j^{sem}$).

After aggregation, ${M}^{sem}$ is initially constructed by aggregating semantically consistent and discriminative cues. We then resolve mask overlaps and sort the resulting masks to obtain the final ${M}^{sem}$.
\begin{equation}
	\label{deqn_ex6}
	{M}^{sem} = Sort(NoOverlap({M}^{sem})), 
\end{equation}
where $NoOverlap(\cdot)$ indicates that masks with smaller areas are given higher priority when removing overlapping pixels. With semantic-level aggregation, ${M}^{sem}$ effectively suppresses fragmented and locally inconsistent regions. During the overlap-handling process, it does not introduce new fragments but instead produces more accurate semantic masks. Moreover, Eq. \ref{deqn_ex2} is applied to generate the final ${P}^{sem}$. The resulting semantic-level masks ${M}^{sem}$ and prototypes ${P}^{sem}$ constitute the output of SMAM.

\begin{figure}[tp]
	\centering
\includegraphics[width=\linewidth]{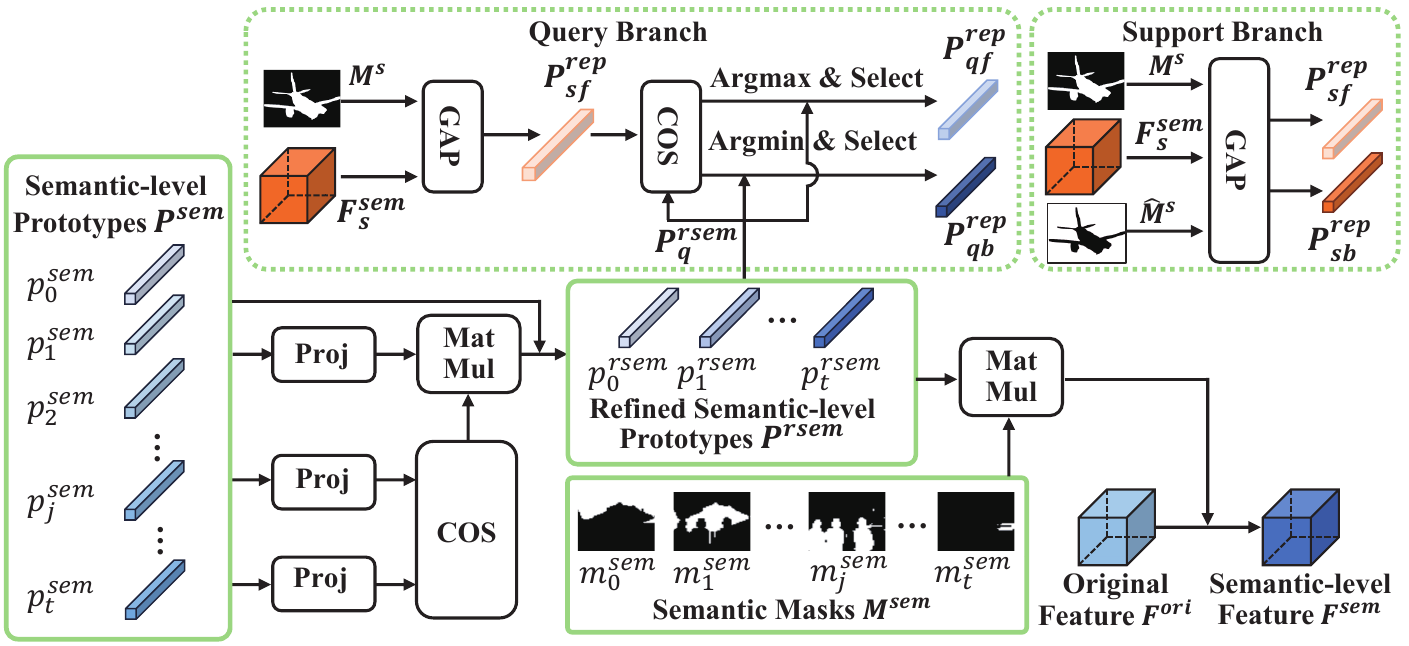}
	\caption{Illustration of the Semantic-level Feature Refinement Module (SFRM).}
	\vspace{-12pt}
	\label{fig5}
\end{figure} 
\subsection{ Semantic-level Feature Refinement Module}
\hspace{1em}We observe that stable correspondence requires not only isolated semantic-level cues but also their contextual and relational structure. 
Accordingly, we propose the Semantic-level Feature Refinement Module (SFRM) in Fig.~\ref{fig5} to refine the semantic prototypes $P^{sem}$ produced by SMAM. 
By explicitly modeling global context and inter-prototype relationships, SFRM outputs refined prototypes ${P}^{rsem}$, improving robustness to domain shift.
Then, ${P}^{rsem}$ is leveraged to generate robust semantic-level features $F^{sem}$. 
Moreover, we integrate the support and query representations into a fused prototype $P^{f}$ to mitigate intra-class variance. 
Ultimately, based on $F^{sem}$ and $P^{f}$, we establish generalizable and stable support--query correspondences for final segmentation.
\\\textbf{Semantic-level Feature.}\hspace{0.5em}
To explicitly capture the aforementioned contextual and relational structures, we introduce a self-attention mechanism over the initial prototypes $P^{sem}$.

Specifically, we first compute the pairwise semantic correlations ${S}^{corr}\in\mathbb{R}^{{T}\times{T}}$ among prototypes in ${P}^{sem}$ using cosine similarity, and integrate them with ${P}^{sem}$ through matrix multiplication. Then, the resulting prototypes are fused with ${P}^{sem}$ in a residual manner to generate refined semantic-level prototypes ${P}^{rsem}\in\mathbb{R}^{{T}\times{C}}$. 
\begin{equation}
	\label{deqn_ex7}
	{S}^{corr} = COS({Proj}({P}^{sem}),{Proj}({P}^{sem})),
\end{equation}
\begin{equation}
	\label{deqn_ex8}
	{P}^{rsem} = MatMul({S}^{corr},{Proj}({P}^{sem}))+{P}^{sem}, 
\end{equation}
where ${Proj}(\cdot)$represents the linear layers and $MatMul(\cdot)$ denotes the matrix multiplication. In this way, ${P}^{rsem}$ captures global context and inter-semantic dependencies.

After obtaining ${P}^{rsem}$, we restore its spatial structure by performing matrix multiplication with semantic masks ${M}^{sem}$, and generate semantic-level feature ${F}^{sem}\in\mathbb{R}^{{H}\times{W}\times{C}}$ in a residual manner.
\begin{equation}
	\label{deqn_ex9}
	{F}^{sem} = MatMul({M}^{sem}, {P}^{rsem})+{F}^{ori}.
\end{equation}

\hspace{-10pt}\textbf{Representative Prototypes.}\hspace{0.5em} In previous works \cite{li2025dual,peng2025sam,fan2022self,nie2024cross}, the SSP framework typically relies on the support set to generate the initial segmentation of the query image.
However, numerous studies \cite{wen2024dual,xu2024hybrid,gao2022drnet,zhang2023fgnet,wang2023focus,liu2022intermediate} have revealed intra-class variance between support and query images, highlighting that relying on support information alone is insufficient for accurate query segmentation. To address this limitation, we extract representative prototypes from both the support and query images, and integrate them to obtain fused prototypes ${P}^{f}$,  providing comprehensive guidance for target segmentation.

For the query branch, without access to ground-truth masks, we construct representative query information from ${P}^{rsem}_{q}$. Specifically, we first apply global average pooling (GAP) to generate representative support foreground prototype ${P}^{rep}_{sf}\in\mathbb{R}^{C}$. Then, we compute the cosine similarity ${S}^{aff}\in\mathbb{R}^{T}$ between ${P}^{rep}_{sf}$ and ${P}^{rsem}_{q}$ to measure semantic affinity. The most and least similar prototypes in ${P}^{rsem}_{q}$ are used as representative query foreground and background prototypes, denoted as ${P}^{rep}_{qf}\in\mathbb{R}^{C}$ and ${P}^{rep}_{qb}\in\mathbb{R}^{C}$:
\begin{equation}
	\label{deqn_ex10}
	{S}^{aff} = COS({P}^{rep}_{sf},{P}^{rsem}_{q}),
\end{equation}
\begin{equation}
	\setlength{\jot}{2pt}
	\label{deqn_ex11}
	\begin{aligned}
		{P}^{rep}_{qf} &= {Select}({P}^{rsem}_{q}, Argmax({S}^{aff})), \\
		{P}^{rep}_{qb} &= {Select}({P}^{rsem}_{q}, Argmin({S}^{aff})),
	\end{aligned}
\end{equation}
where ${Select}(\cdot,i)$ denotes the prototype selection operation based on the index $i$.

For the support branch, we directly utilize the ground-truth foreground and background masks to generate representative support foreground prototype ${P}^{rep}_{sf}\in\mathbb{R}^{C}$ and background prototype ${P}^{rep}_{sb}\in\mathbb{R}^{C}$ through GAP.

Finally, the support and query prototypes are integrated to produce the fused foreground prototype ${P}^{f}_{f}\in\mathbb{R}^{C}$ and background prototype ${P}^{f}_{b}\in\mathbb{R}^{C}$:
\begin{equation}
	\label{deqn_ex12}
	{P}^{f}_{f/b} = \alpha {P}^{rep}_{sf/sb} + (1- \alpha){P}^{rep}_{qf/qb},
\end{equation}
where $\alpha$ is set as $(1+COS({P}^{rep}_{sf/sb},{P}^{rep}_{qf/qb}))/2$ to adaptively balance the contribution of ${P}^{rep}_{sf/sb}$ and ${P}^{rep}_{qf/qb}$. Given the inputs ${F}^{sem}_{s}$, ${F}^{sem}_{q}$, and ${P}^{f}$, the SSP predicts the final segmentation results.

\section{Experiments}
\label{sec:experiments}
\begin{table*}[t]
	\centering
	\caption{Comparison with previous FSS and state-of-the-art CD-FSS methods for 1-shot and 5-shot segmentation on CD-FSS benchmark, evaluated with the mIoU (\%) metric. Best results are shown in bold.}
	\vspace{-7pt}
	\resizebox{0.85\textwidth}{!}{
		\begin{tabular}{l|c|cc|cc|cc|cc|cc}
			\toprule
			\multirow{2}{*}{Methods} & \multirow{2}{*}{Backbone} &
			\multicolumn{2}{c|}{Deepglobe} &
			\multicolumn{2}{c|}{ISIC} &
			\multicolumn{2}{c|}{Chest X-ray} &
			\multicolumn{2}{c|}{FSS-1000} &
			\multicolumn{2}{c}{Average} \\
			\cline{3-12}
			& & 1-shot & 5-shot & 1-shot & 5-shot & 1-shot & 5-shot & 1-shot & 5-shot & 1-shot & 5-shot \\
			\hline
			\multicolumn{12}{c}{Few-shot Semantic Segmentation Methods} \\
			\hline
			CaNet~\cite{zhang2019canet}(CVPR'19) & Res-50 & 22.3 & 23.1 & 18.2 & 20.2 & 28.4 & 28.6 & 70.7 & 72.0 & 36.6 & 33.0 \\
			PFENet~\cite{tian2020prior}(TPAMI'20)  & Res-50 & 16.9 & 18.0 & 23.3 & 26.8 & 27.2 & 27.6 & 70.9 & 70.5 & 34.6 & 35.0 \\
			HSNet~\cite{min2021hypercorrelation}(ICCV'21) & Res-50 & 29.7 & 35.1 & 31.2 & 35.1 & 51.9 & 54.4 & 77.5 & 81.0 & 47.6 & 51.4 \\
			HDMNet~\cite{peng2023hierarchical}(CVPR'23) & Res-50 & 25.4 & 39.1 & 33.0 & 35.0 & 30.6 & 31.3 & 75.1 & 78.0 & 41.0 & 46.0 \\
			PerSAM~\cite{zhang2024personalize}(ICLR'24) & ViT-base & 36.1 & 40.7 & 23.3 & 25.3 & 30.0 & 30.1 & 60.9 & 66.5 & 37.6 & 40.6 \\
			\hline
			\multicolumn{12}{c}{Cross-domain Few-shot Semantic Segmentation Methods} \\
			\hline
			PATNet~\cite{lei2022cross}(ECCV'22) & Res-50 & 37.9 & 43.0 & 41.2 & 53.6 & 66.6 & 70.2 & 78.6 & 81.2 & 56.1 & 62.0 \\
			DMTNet~\cite{chen2024cross}(IJCAI'24) & Res-50 & 40.1 & 51.2 & 43.6 & 52.4 & 73.7 & 74.3 & 81.5 & 83.3 & 59.7 & 66.0 \\
			APSeg~\cite{he2024apseg}(CVPR'24) & ViT-base & 35.9 & 40.0 & 45.4 & 54.0 & 84.1 & 84.5 & 79.7 & 81.9 & 61.3 & 65.1 \\
			ABCDFSS~\cite{herzog2024adapt}(CVPR'24) & Res-50 & 42.6 & 49.0 & 45.7 & 53.9 & 79.8 & 81.4 & 79.1 & 76.0 & 60.7 & 65.0 \\
			DR-Adapter~\cite{su2024domain}(CVPR'24) & Res-50 & 41.3 & 54.1 & 47.7 & 48.9 & 82.4 & 82.3 & 79.1 & 80.4 & 60.9 & 65.4 \\
			APM~\cite{tong2024lightweight}(NIPS'24) & Res-50 & 40.9 & 50.1 & 41.7 & 51.2 & 78.3 & 82.8 & 80.1 & 81.8 & 60.7 & 66.5 \\
			IFA~\cite{nie2024cross}(CVPR'24) & Res-50 & 50.6 & 58.8 & 66.3 & 69.8 & 74.0 & 74.6 & 80.1 & 82.4 & 67.8 & 71.4 \\
			LoEC~\cite{liu2025devil}(CVPR'25) & ViT-base & 42.1 & 51.5 & 52.9 & 62.4 & 83.9 & 84.1 & 81.1 & 83.7 & 65.0 & 70.4 \\
			DFN~\cite{tongadapter}(ICML'25) & ViT-base & 39.5 &47.7 & 50.4 & 58.5 & 83.2 &87.1 & 83.0 &\textbf{85.7} & 64.0 &69.8 \\
			SDRC~\cite{tongself}(ICML'25) & ViT-base & 43.2 &46.8 & 46.6 &82.9 &84.8 & 74.6 & 80.3 &82.6 & 63.2 &67.3 \\
			DATO~\cite{li2025dual}(CVPR'25) & Res-50 & 51.1 & 59.3 & 68.8 & 70.3 & 79.6 & 81.1 & 81.8 & {84.6} & 70.3 & 73.8 \\
			GPRN~\cite{peng2025sam}(AAAI'25) & Res-50 & 51.7 & 59.3 & 66.8 & 72.2 &  \textbf{87.0} & 87.1 & 81.1 & 82.6 & 71.7 & 75.3 \\
			\rowcolor{gray!20}
			SARNet(ours) & Res-50 & \textbf{52.3} & \textbf{59.9} & \textbf{69.2} & \textbf{73.2} & 86.5 & \textbf{87.3} & \textbf{83.1} & 84.3 & \textbf{72.8} & \textbf{76.2} \\
			\bottomrule
	\end{tabular}
	}
	\label{tab2}
\end{table*}

\subsection{Experimental Settings}
\textbf{Datasets and Evaluation Metrics.}\hspace{0.5em} For fair comparison with previous methods, we adopt the widely used data preprocessing procedures \cite{lei2022cross}. PASCAL VOC 2012 dataset \cite{everingham2010pascal} with SBD augmentation \cite{hariharan2011semantic} serves as the training dataset, which contains 20 common object categories. Then, we evaluate the trained models on four target domains: FSS-1000 \cite{li2020fss}, Deepglobe \cite{demir2018deepglobe}, ISIC \cite{8363547,tschandl2018ham10000}, and Chest X-ray \cite{candemir2013lung,jaeger2013automatic}. These target datasets encompass satellite images, medical screenings, and tiny daily objects, fully verifying the cross-domain capability of our model. Following common baselines \cite{nie2024cross, peng2025sam}, mean intersection over union (mIoU) is adopted as the evaluation metric for experiments.
\\\textbf{Implementation Details.}\hspace{0.5em} Following previous approaches \cite{nie2024cross,li2025dual,peng2025sam}, we adopt SSP \cite{fan2022self} as the baseline framework with a ResNet-50 backbone \cite{he2016deep} pretrained on ImageNet \cite{russakovsky2015imagenet}. The model is trained on the source domain (PASCAL VOC \cite{everingham2010pascal}) for 5 epochs using SGD (momentum 0.9), with a learning rate of 0.001 and a batch size of 6. Consistent with GPRN \cite{peng2025sam}, all images are resized to 400×400 for CNN input and 1024×1024 for SAM input. In this setting, the number of initial masks ($N$) is 41. During fine-tuning, the learning rate is set to 0.001 for Deepglobe and ISIC, and 0.0003 for Chest X-ray and FSS-1000. In the testing phase, 2,400 episodes are sampled from FSS-1000 to evaluate the model on this dataset. Similarly, 600 episodes are sampled to evaluate the model on the remaining datasets (ISIC, Deepglobe, and Chest X-ray). The adaptive point selection strategy \cite{peng2025sam} is also applied for more accurate segmentation results. The final results are averaged over five random seeds. Our model is built upon the PyTorch framework and all experiments are conducted on the NVIDIA GeForce RTX 3090 GPUs.

\begin{figure*}[!t]
	\centering
	\centering
	{\scriptsize{\rotatebox{90}{\thinspace}}}
	{\scriptsize{\rotatebox{90}{\thinspace}}}\quad\thinspace 
	\begin{minipage}{0.10\linewidth}	
		\centering
		{\scriptsize{\thinspace\thinspace\thinspace\thinspace\thinspace\thinspace\thinspace\thinspace\thinspace\thinspace\thinspace\thinspace Support Image}}
	\end{minipage}
	\begin{minipage}{0.10\linewidth}	
		\centering
		{\scriptsize{\thinspace\thinspace\thinspace\thinspace\thinspace\thinspace\thinspace\thinspace\thinspace\thinspace Support Mask}}
	\end{minipage}
	\begin{minipage}{0.10\linewidth}	
		\centering
		{\scriptsize{\thinspace\thinspace\thinspace\thinspace\thinspace\thinspace\thinspace Query Image}}
	\end{minipage}
	\begin{minipage}{0.10\linewidth}	
		\centering
		{\scriptsize{\thinspace\thinspace\thinspace\thinspace Query Mask}}
	\end{minipage}
	\begin{minipage}{0.10\linewidth}	
		\centering
		{\scriptsize{Baseline}}
	\end{minipage}
	\begin{minipage}{0.10\linewidth}	
		\centering
		{\scriptsize{\thinspace\thinspace${{R}}^{fra}$}}
	\end{minipage}
	\begin{minipage}{0.10\linewidth}	
		\centering
		{\scriptsize{\thinspace\thinspace${{M}}^{fra}$}}
	\end{minipage}	
	\begin{minipage}{0.10\linewidth}	
		\centering
		{\scriptsize\scriptsize{\thinspace\thinspace${{R}}^{sem}$}}
	\end{minipage}	
	\begin{minipage}{0.1\linewidth}	
		\centering
		{\scriptsize{Ours\thinspace\thinspace\thinspace\thinspace}}
	\end{minipage}\\
	\vspace{0.2ex}
	{\scriptsize{\rotatebox{90}{\quad\ \thinspace\thinspace Deepglobe}}}
	{\scriptsize{\rotatebox{90}{ \quad\ \ \thinspace\thinspace\thinspace (water)}}}
	{\includegraphics[width=0.095\textwidth,height=0.09\textwidth]{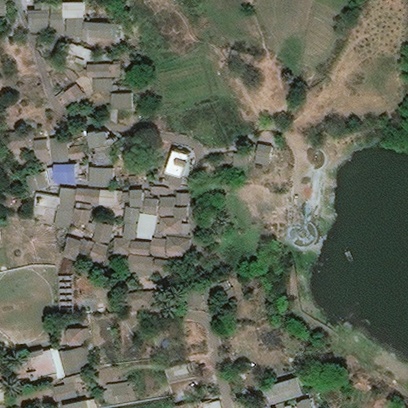}}
	\thinspace
	{\includegraphics[width=0.095\textwidth,height=0.09\textwidth]{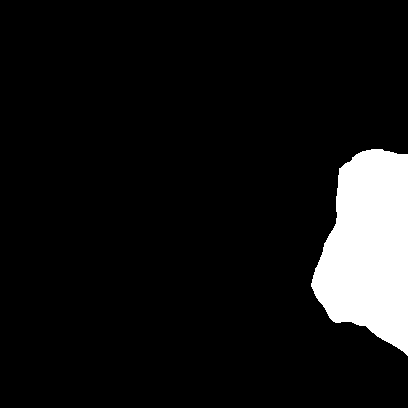}}
	\thinspace
	{\includegraphics[width=0.095\textwidth,height=0.09\textwidth]{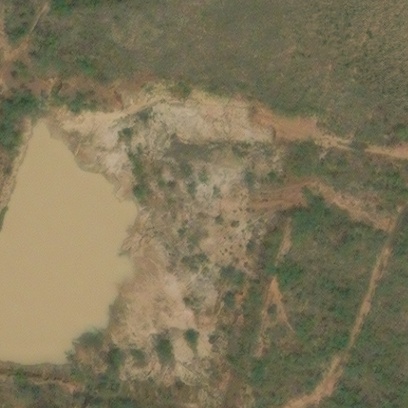}}
	\thinspace
	{\includegraphics[width=0.095\textwidth,height=0.09\textwidth]{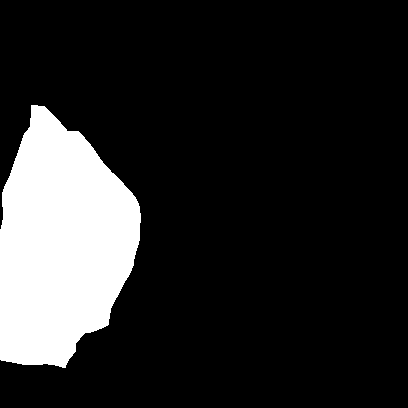}}
	\thinspace
	{\includegraphics[width=0.095\textwidth,height=0.09\textwidth]{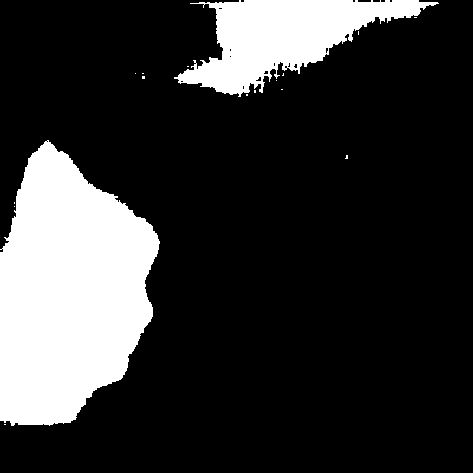}}
	\thinspace
	{\includegraphics[width=0.095\textwidth,height=0.09\textwidth]{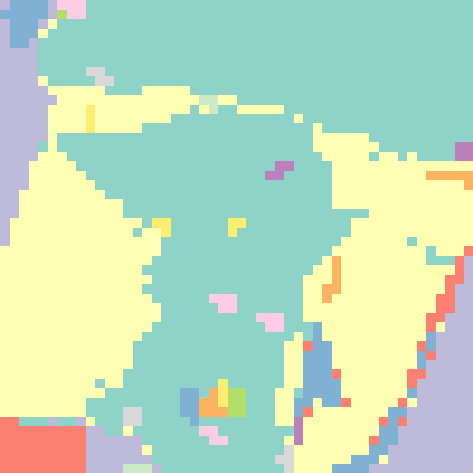}}
	\thinspace
	{\includegraphics[width=0.095\textwidth,height=0.09\textwidth]{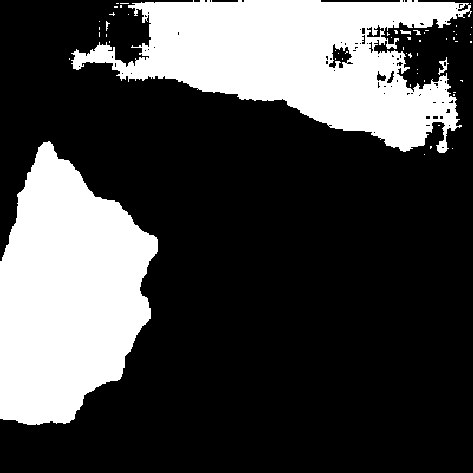}}
	\thinspace
	{\includegraphics[width=0.095\textwidth,height=0.09\textwidth]{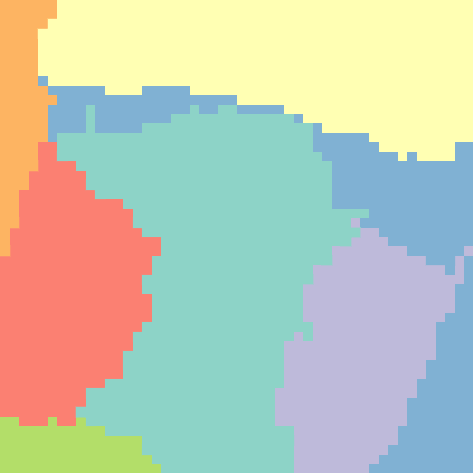}}
	\thinspace
	{\includegraphics[width=0.095\textwidth,height=0.09\textwidth]{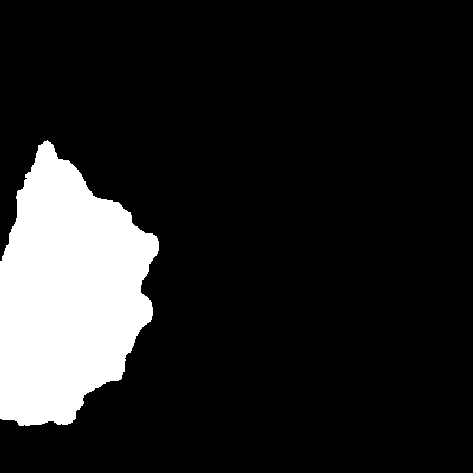}}
	
	\vspace{0.4ex}
	{\scriptsize{\rotatebox{90}{ \quad\quad\thinspace ISIC}}}
	{\scriptsize{\rotatebox{90}{ \quad\quad (NV)}}}\thinspace\thinspace\!
	{\includegraphics[width=0.095\textwidth,height=0.09\textwidth]{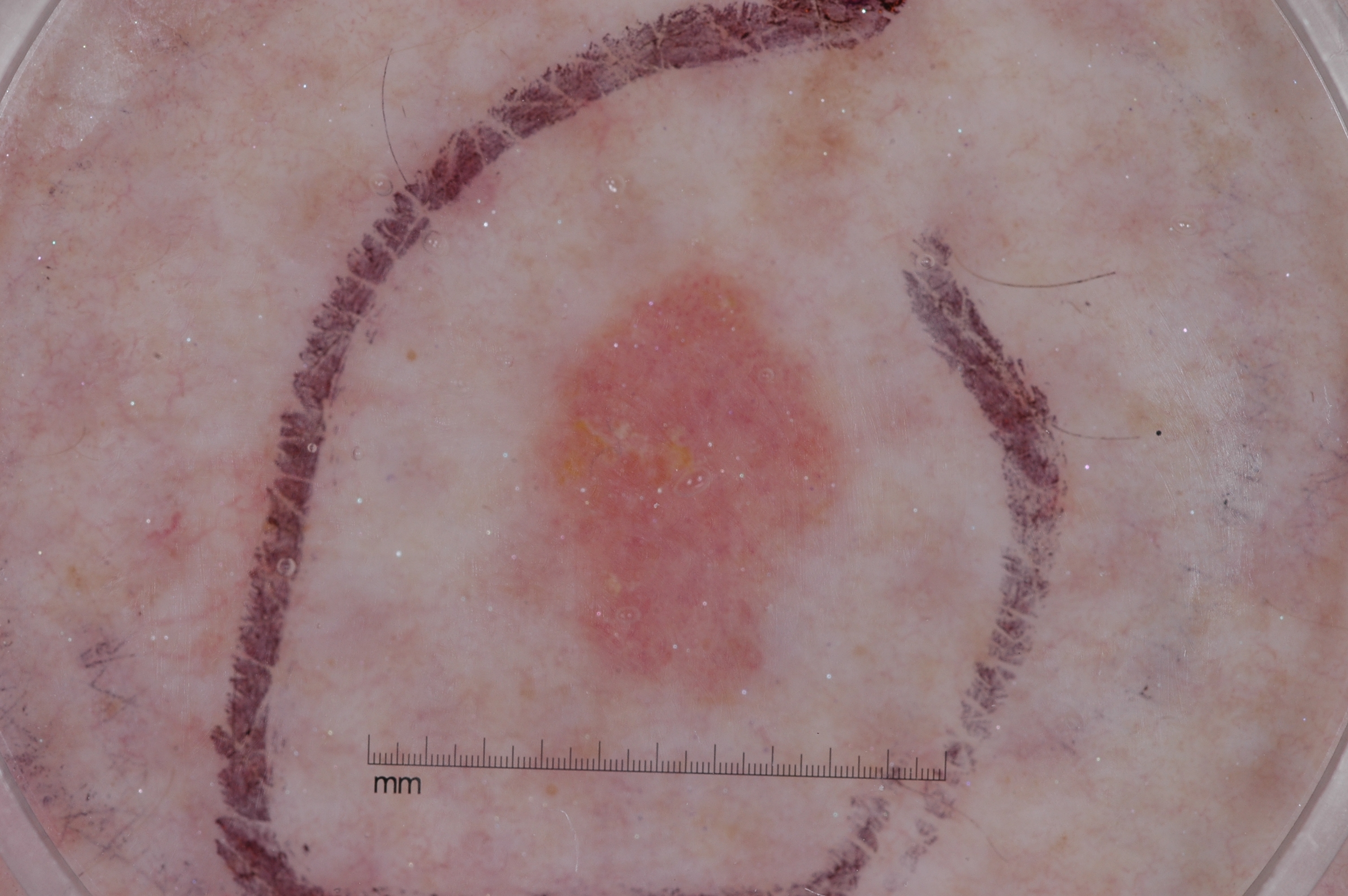}}
	\thinspace
	{\includegraphics[width=0.095\textwidth,height=0.09\textwidth]{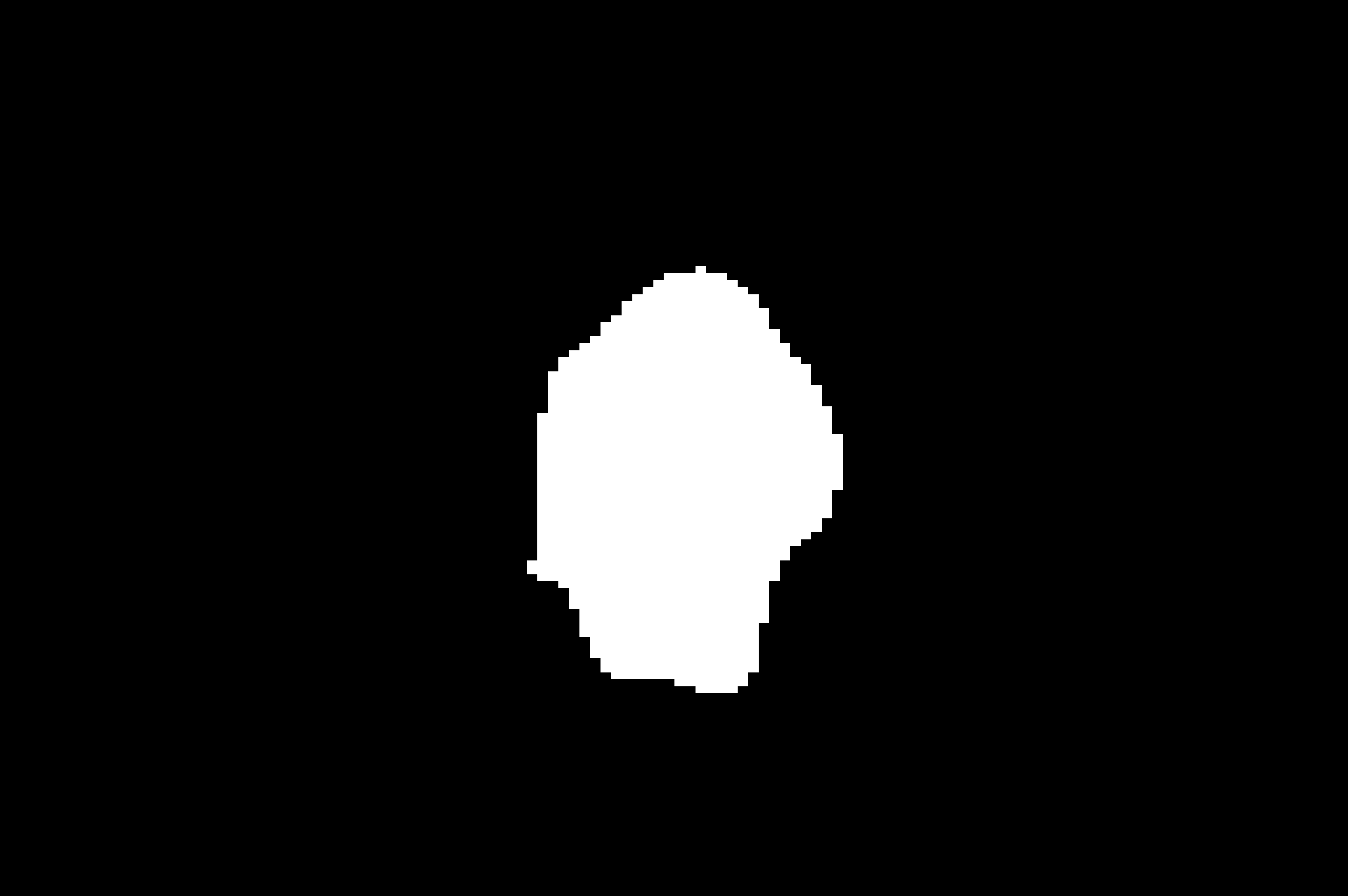}}
	\thinspace
	{\includegraphics[width=0.095\textwidth,height=0.09\textwidth]{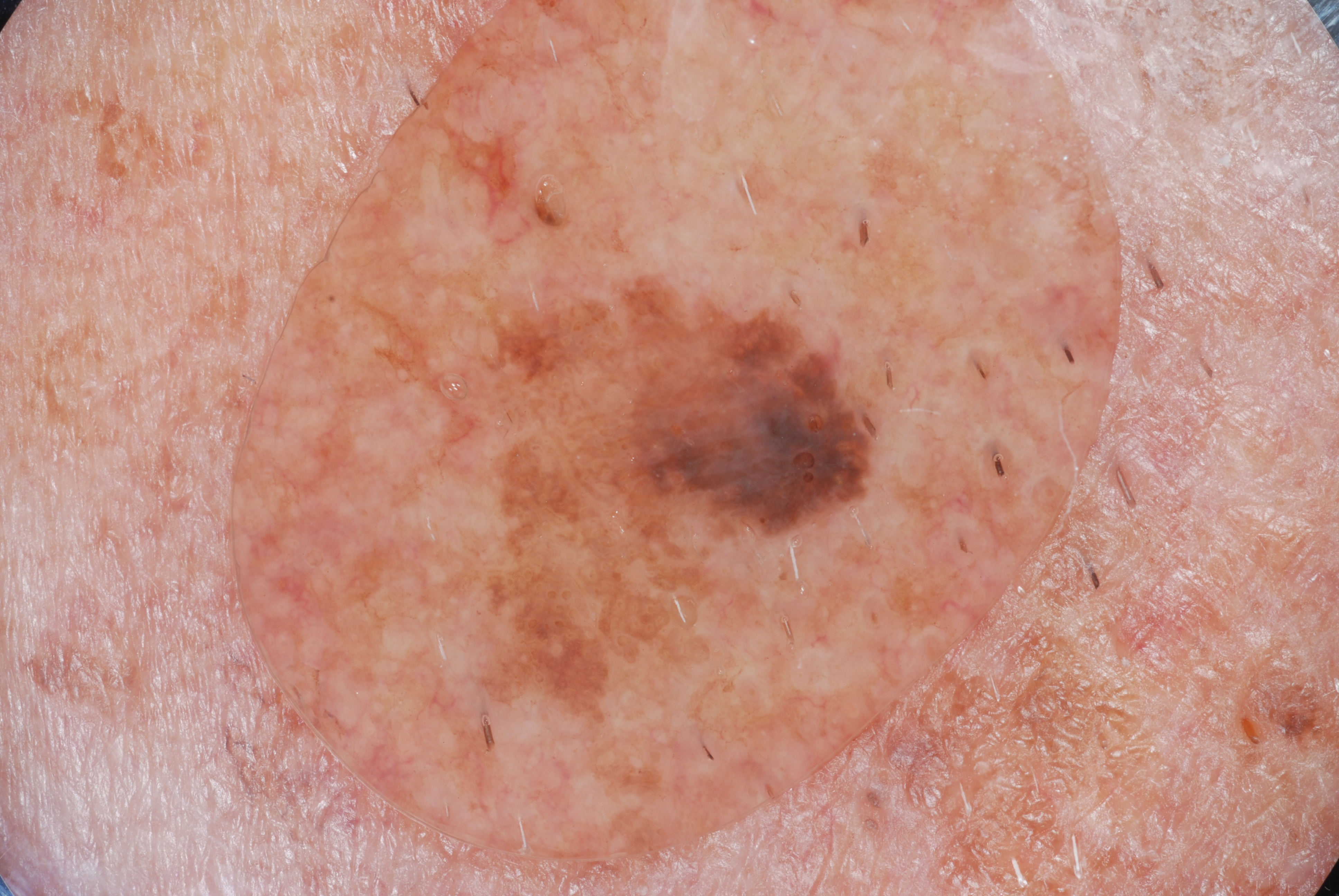}}
	\thinspace
	{\includegraphics[width=0.095\textwidth,height=0.09\textwidth]{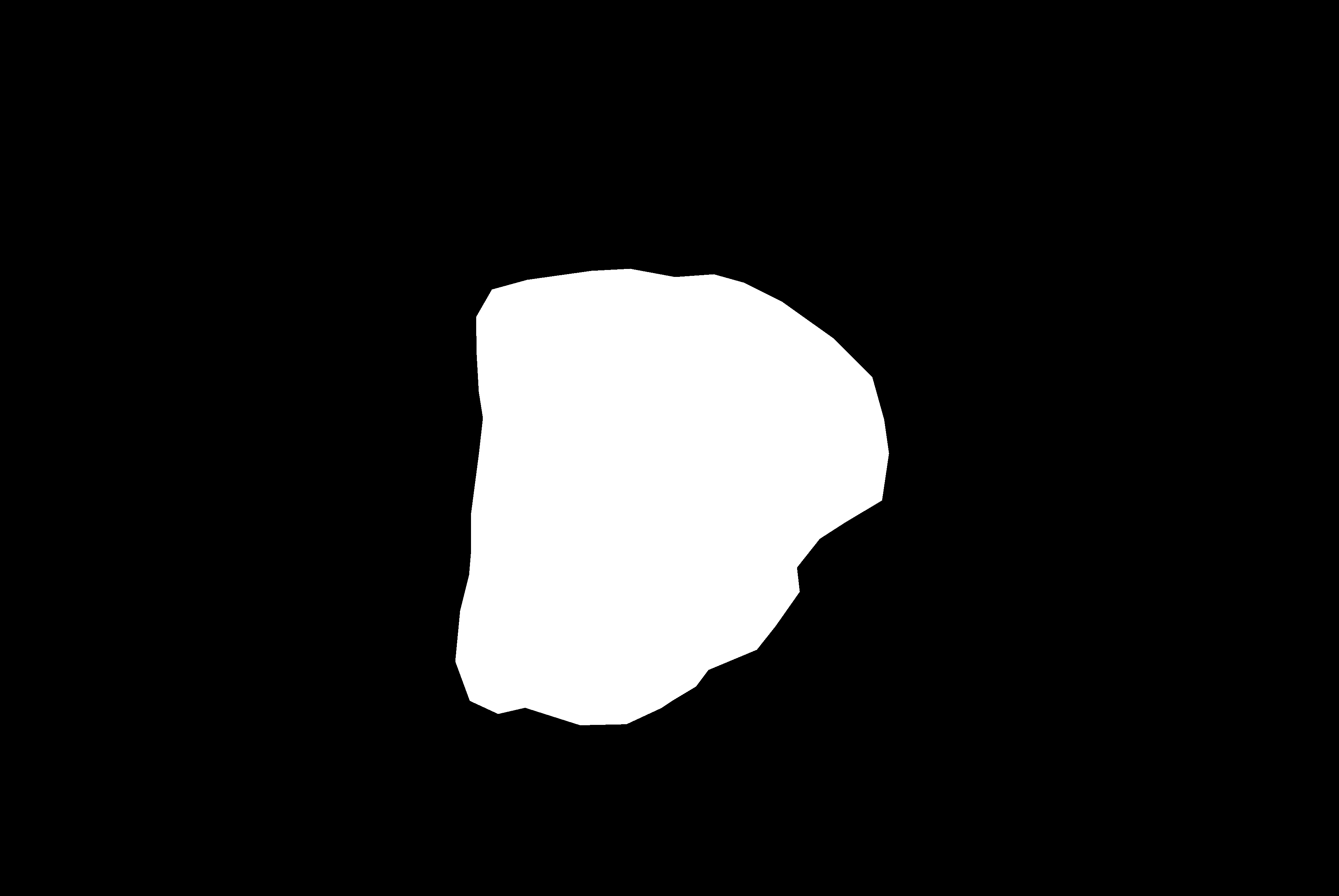}}
	\thinspace
	{\includegraphics[width=0.095\textwidth,height=0.09\textwidth]{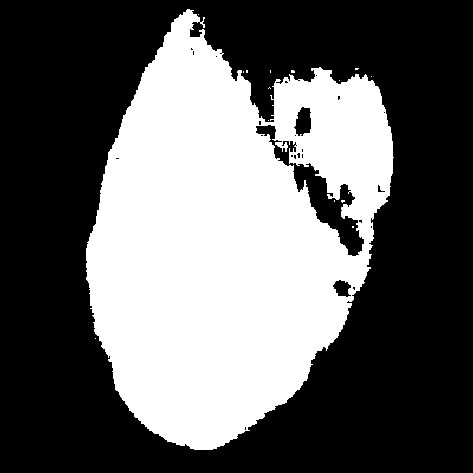}}
	\thinspace
	{\includegraphics[width=0.095\textwidth,height=0.09\textwidth]{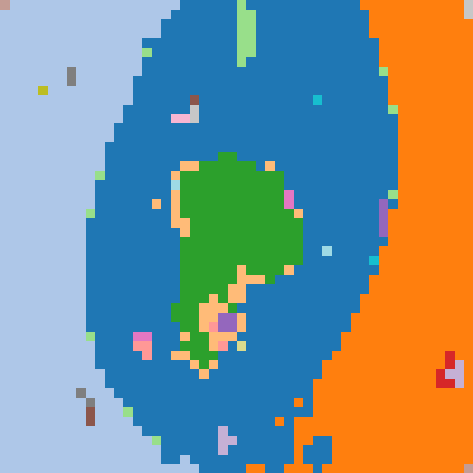}}
	\thinspace
	{\includegraphics[width=0.095\textwidth,height=0.09\textwidth]{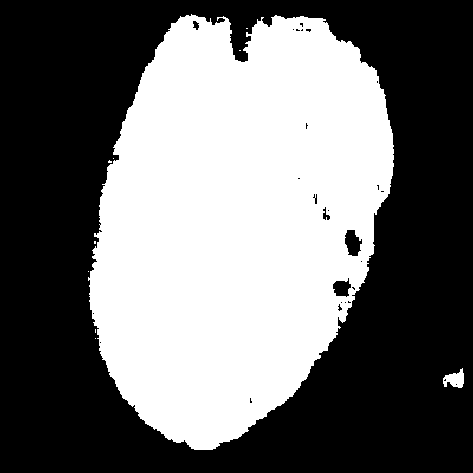}}
	\thinspace
	{\includegraphics[width=0.095\textwidth,height=0.09\textwidth]{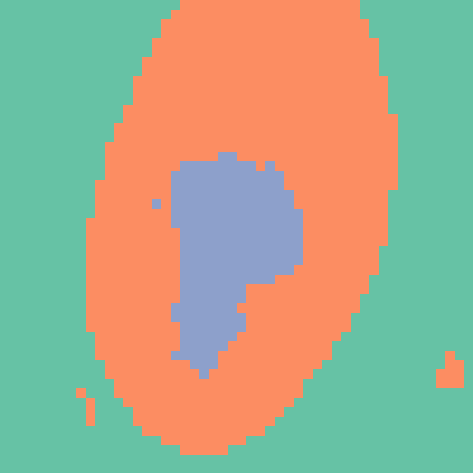}}
	\thinspace
	{\includegraphics[width=0.095\textwidth,height=0.09\textwidth]{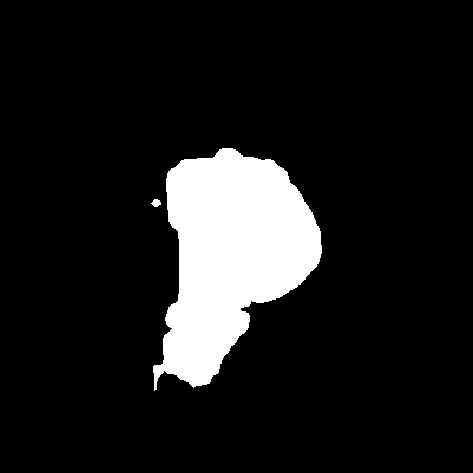}}
	
	\vspace{0.4ex}
	{\scriptsize{\rotatebox{90}{\quad Chest X-ray}}}
	{\scriptsize{\rotatebox{90}{\qquad\thinspace (lung)}}}
	{\includegraphics[width=0.095\textwidth,height=0.09\textwidth]{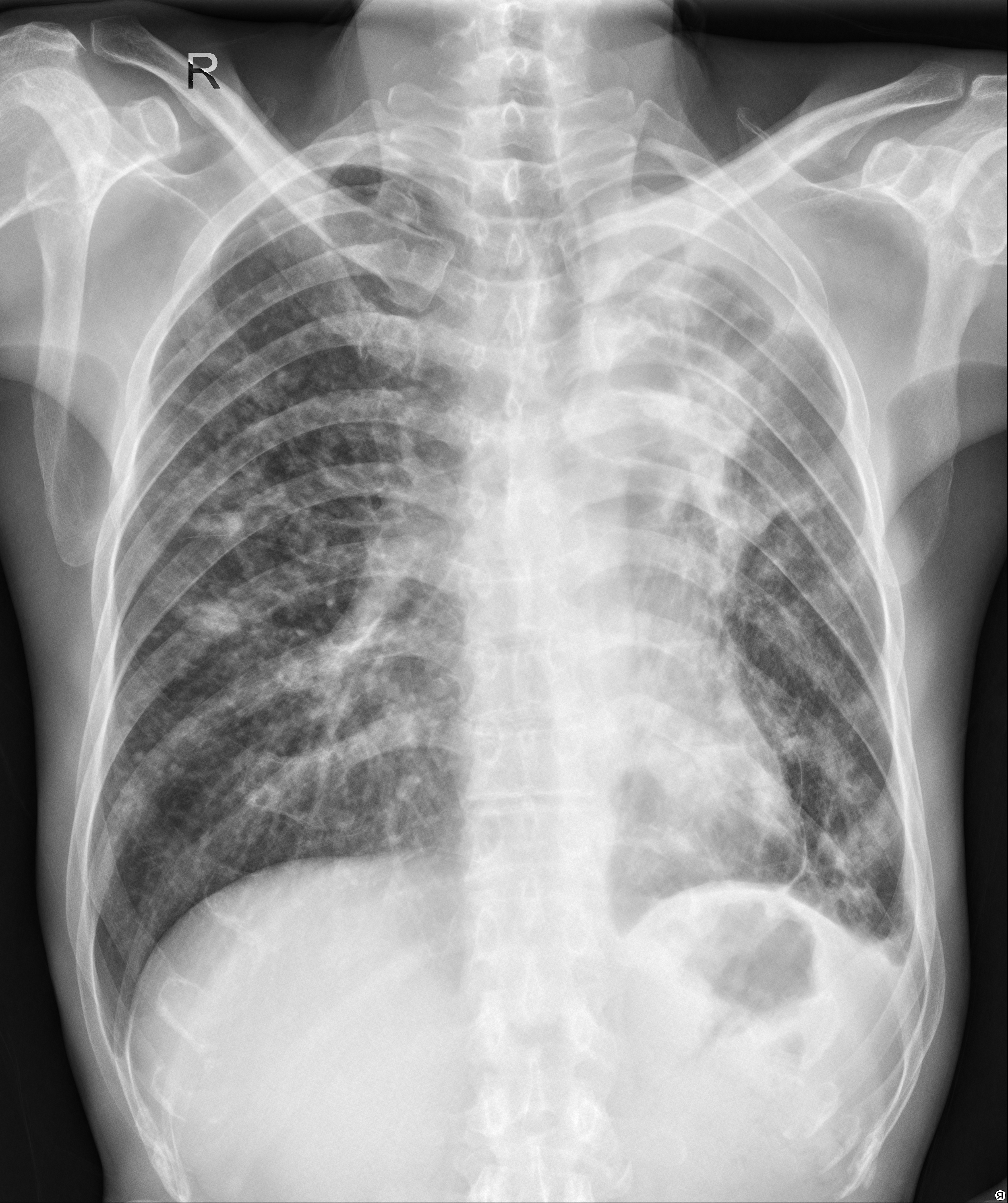}}
	\thinspace
	{\includegraphics[width=0.095\textwidth,height=0.09\textwidth]{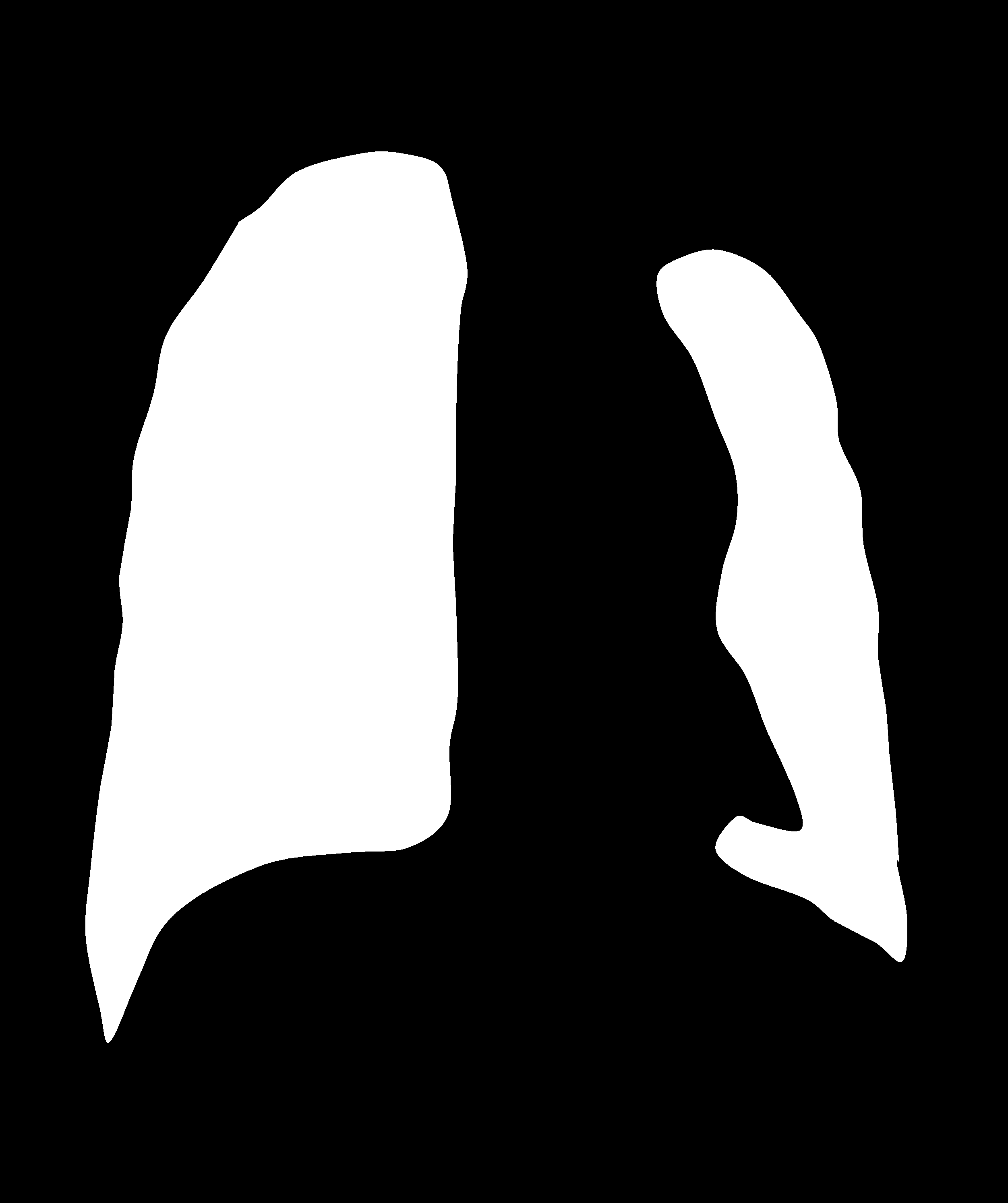}}
	\thinspace
	{\includegraphics[width=0.095\textwidth,height=0.09\textwidth]{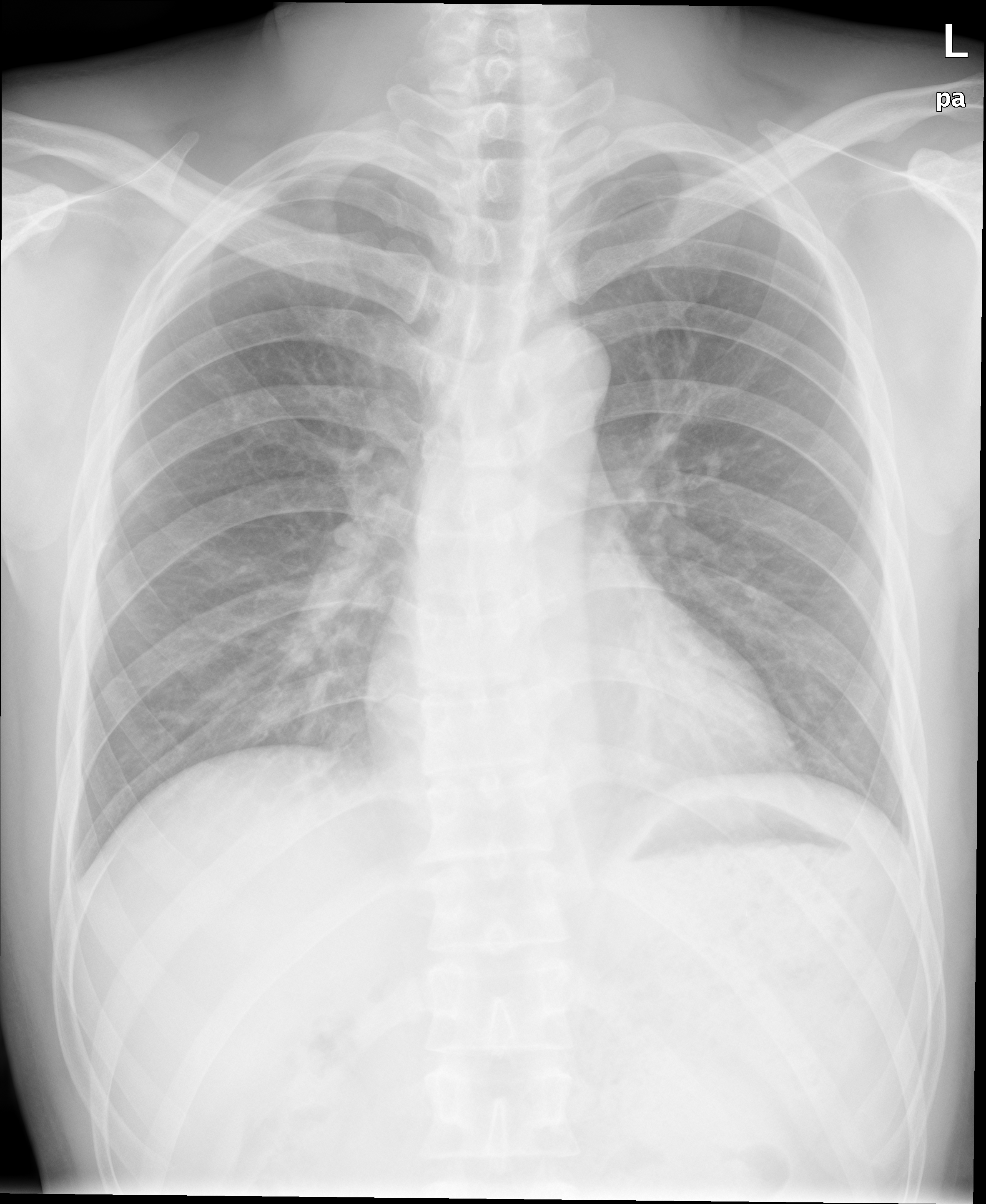}}
	\thinspace
	{\includegraphics[width=0.095\textwidth,height=0.09\textwidth]{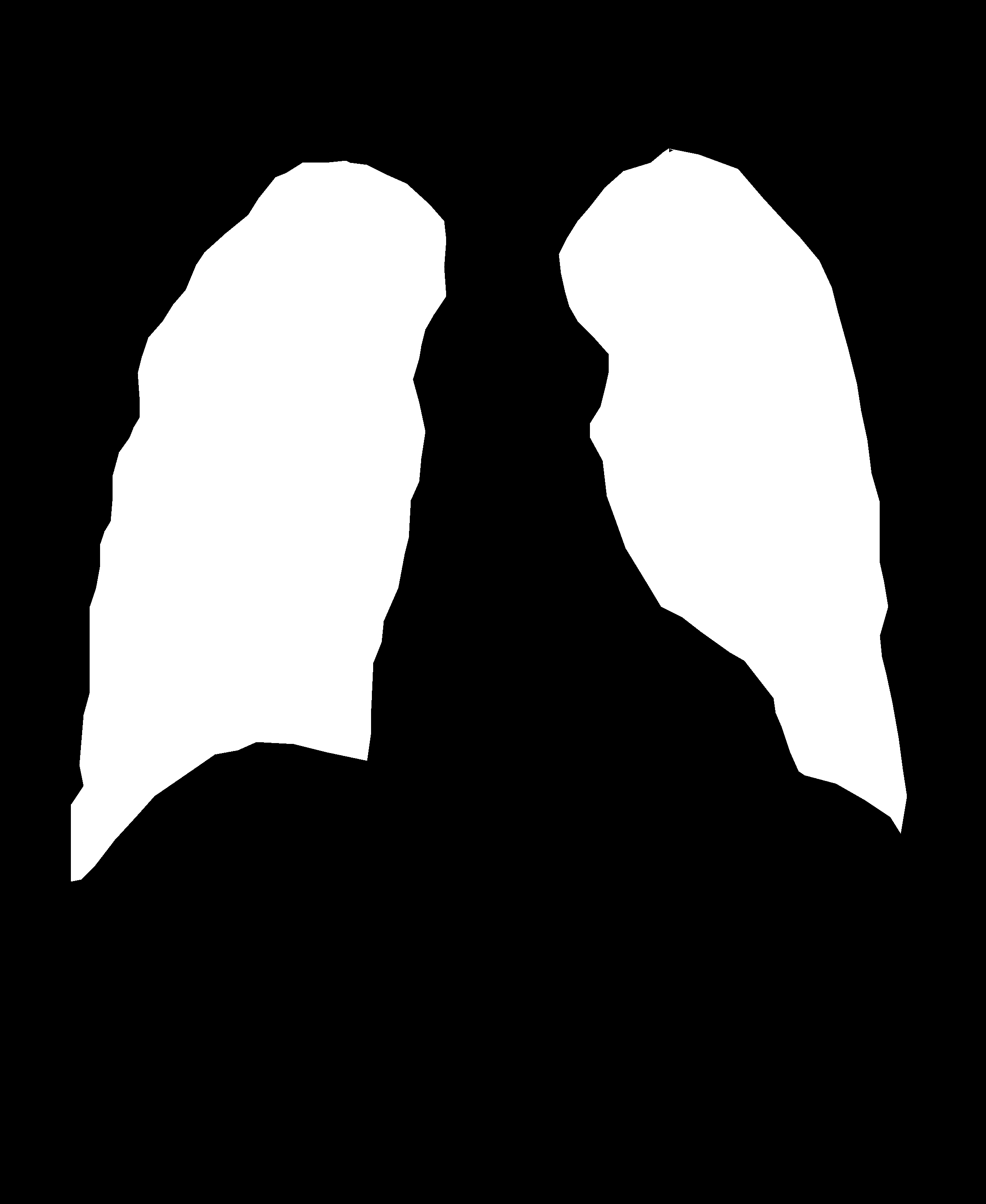}}
	\thinspace
	{\includegraphics[width=0.095\textwidth,height=0.09\textwidth]{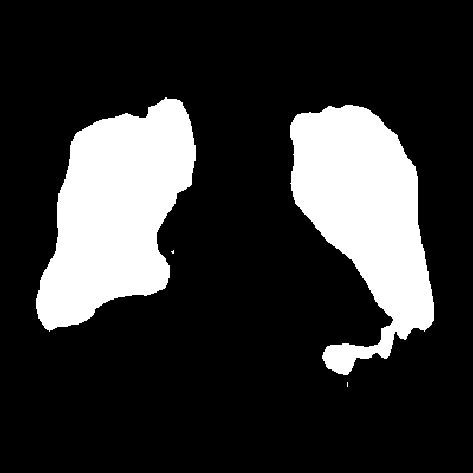}}
	\thinspace
	{\includegraphics[width=0.095\textwidth,height=0.09\textwidth]{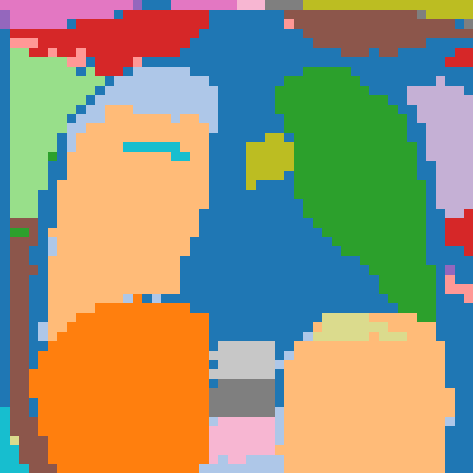}}
	\thinspace
	{\includegraphics[width=0.095\textwidth,height=0.09\textwidth]{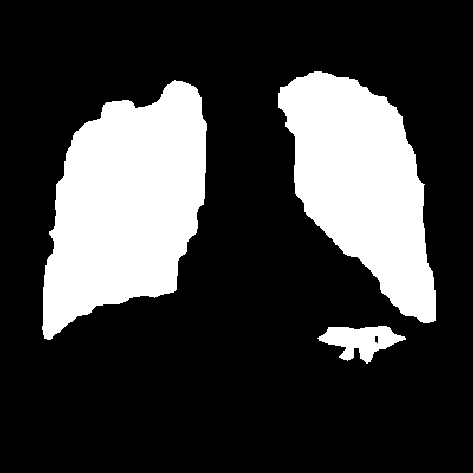}}
	\thinspace
	{\includegraphics[width=0.095\textwidth,height=0.09\textwidth]{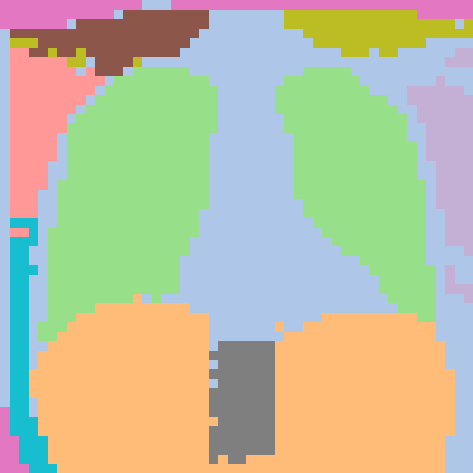}}
	\thinspace
	{\includegraphics[width=0.095\textwidth,height=0.09\textwidth]{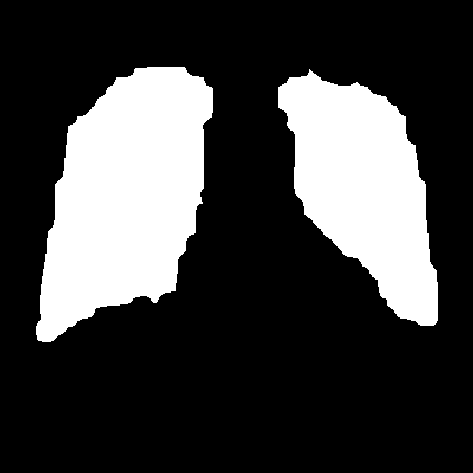}}
	
	\vspace{0.4ex}
	{\scriptsize{\rotatebox{90}{\quad\thinspace\ \ FSS-1000}}}
	{\scriptsize{\rotatebox{90}{\quad\ \ (bee\_eater)}}}\thinspace\thinspace\!
	{\includegraphics[width=0.095\textwidth,height=0.09\textwidth]{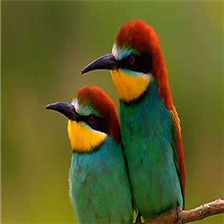}}
	\thinspace
	{\includegraphics[width=0.095\textwidth,height=0.09\textwidth]{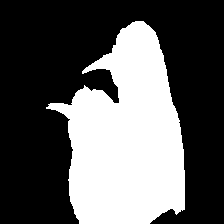}}
	\thinspace
	{\includegraphics[width=0.095\textwidth,height=0.09\textwidth]{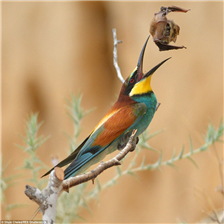}}
	\thinspace
	{\includegraphics[width=0.095\textwidth,height=0.09\textwidth]{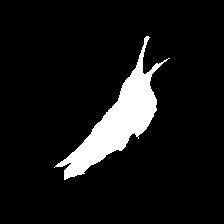}}
	\thinspace
	{\includegraphics[width=0.095\textwidth,height=0.09\textwidth]{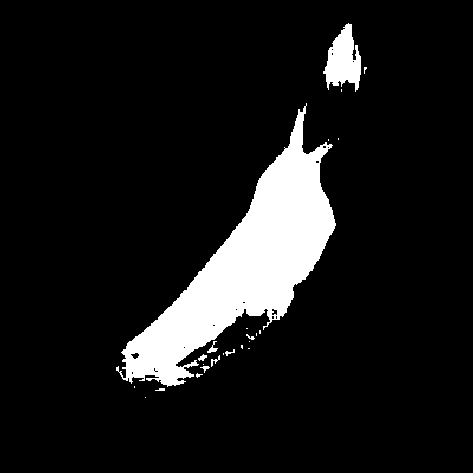}}
	\thinspace
	{\includegraphics[width=0.095\textwidth,height=0.09\textwidth]{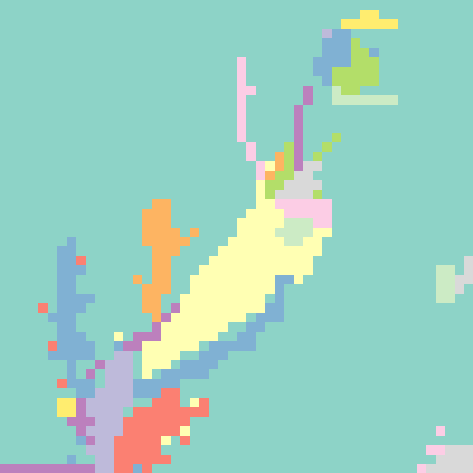}}
	\thinspace
	{\includegraphics[width=0.095\textwidth,height=0.09\textwidth]{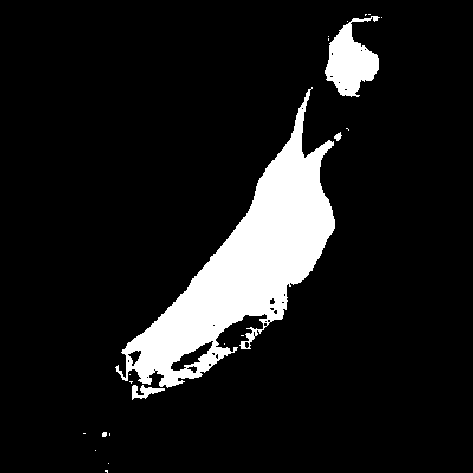}}
	\thinspace
	{\includegraphics[width=0.095\textwidth,height=0.09\textwidth]{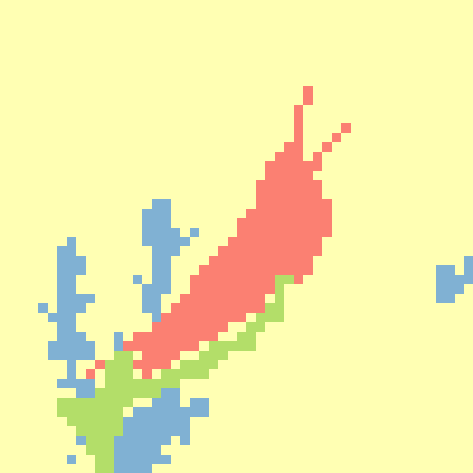}}
	\thinspace
	{\includegraphics[width=0.095\textwidth,height=0.09\textwidth]{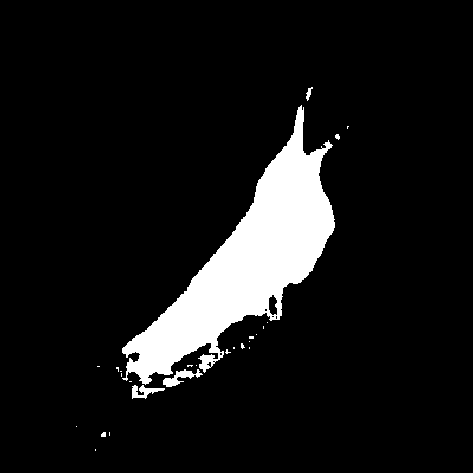}}
	
	\vspace{-6pt}	
	\caption{Qualitative results of our SARNet, fragment-level method and baseline method. Each column from left to right represents the support image, support mask, query image, query mask, baseline prediction, fragment-level representations ${R}^{fra}$, fragment-level prediction ${M}^{fra}$, semantic-level representations ${R}^{sem}$, and our prediction, respectively. ``NV" denotes the melanocytic nevus category in ISIC datasets.}
	\label{fig6}
	\vspace{-4pt}
\end{figure*}

\subsection{Comparison with State-of-the-Arts}
\textbf{Quantitative results.}\hspace{0.5em}
Table~\ref{tab2} compares SARNet with prior CD-FSS methods under 1-shot and 5-shot settings. Beyond feature transferability, our key design is correspondence granularity selection: SARNet constructs support--query correspondences on semantic-level entities rather than coarse image-level features or overly fine fragment-level cues. With a ResNet-50 backbone, SARNet achieves 72.8\%/76.2\% mIoU on average for 1-shot/5-shot, surpassing the previous state-of-the-art GPRN~\cite{peng2025sam} by +1.1/+0.9 points. Notably, SARNet yields clear gains on the challenging target domains such as Deepglobe and ISIC, where domain shifts and local appearance variations often make coarse image-level matching biased and fragment-level matching noisy. These results robustly validate that selecting a semantic granularity leads to more stable and transferable support--query correspondence under cross-domain settings.
\\\textbf{Qualitative results.}\hspace{0.5em} 
To illustrate the effect of correspondence granularity selection, Fig.~\ref{fig6} visualizes the predictions of the image-level baseline (removing SMAM and SFRM), a fragment-level variant, and our SARNet. The baseline often exhibits coarse, background-biased activations across domains (e.g., confusing the land, normal skin, or non-lung regions with the target). Meanwhile, the fragment-level variant introduces noisy local correspondences due to over-fragmented cues, producing scattered responses and false positives. In contrast, SARNet operates at the suitable semantic-level granularity: our semantic representations $R^{sem}$ are significantly more cohesive and target-focused than the fragment representations $R^{fra}$, leading to cleaner masks across Deepglobe, ISIC, Chest X-ray, and FSS-1000. This visual evidence explicitly demonstrates that using more fragments does not necessarily yield better correspondence; rather, resolving the granularity dilemma via semantic-level modeling is crucial for robust cross-domain matching.

\subsection{Ablation Study}
\begin{table}[t]
	\belowrulesep=0pt
	\aboverulesep=0pt
	\centering
	\caption{Component-wise ablation study of SARNet.}
	\scriptsize
	\setlength{\tabcolsep}{3pt}
	\renewcommand{\arraystretch}{1.2}
	\vspace{-6pt}
	\resizebox{0.97\linewidth}{!}{ 
		\begin{tabular}{c|c|c|cccc|c}
			\toprule
			SMAM  & SFRM  & APS  & Deepglobe & ISIC & Chest X-ray & FSS-1000 & Average \\
			\midrule
			& & & 49.8& 68.1& 78.4& 75.9& 68.1 \\
			\checkmark & & &50.3& 69.0 &82.6 &80.4 &70.6\\
			& \checkmark & &49.9 &65.7 &74.4 &81.2 &67.8 \\
			\checkmark & \checkmark & &51.8 &\textbf{70.2} &82.3 &81.6 &71.5 \\
			\rowcolor{gray!20}
			\checkmark & \checkmark & \checkmark & \textbf{52.3} & 69.2 & \textbf{86.5} & \textbf{83.1} & \textbf{72.8} \\
			\bottomrule
		\end{tabular}
	}
	\label{tab3}
	\vspace{-6pt}
\end{table}

\textbf{Component-wise Ablation of SARNet.}\hspace{0.5em}
Table~\ref{tab3} validates the effectiveness of each component from the perspective of correspondence granularity selection.
Here, the baseline corresponds to image-level matching, SFRM-only refines initial-mask-level prototypes from $M^{ini}$, and SMAM lifts the representation to the semantic level ($M^{sem}$).
The image-level baseline achieves 68.1\% mIoU.
Adding SMAM improves mIoU to 70.6\% (\(+2.5\%\)), indicating that aggregating SAM cues into \textit{semantic-level} entities provides a more suitable granularity for cross-domain correspondence.
In contrast, enabling SFRM alone slightly degrades performance (67.8\%, \(-0.3\%\)), since relation modeling on the \textit{initial-mask-level} prototypes derived from $M^{ini}$ (without semantic aggregation) can be affected by redundant and overlapping mask cues, amplifying unstable local interference under domain shift.
When SMAM and SFRM are combined, performance further rises to 71.5\% (\(+3.4\%\) over baseline), showing that semantic-level aggregation is a prerequisite for effective contextual/relational refinement.
Finally, applying APS at test time yields 72.8\%, providing an additional test-time refinement while preserving the conclusion that \textit{semantic-level} correspondence leads to more stable cross-domain matching.
\begin{table}[t]
	\belowrulesep=0pt
	\aboverulesep=0pt
	\centering \scriptsize
	\setlength{\tabcolsep}{3pt}
	\renewcommand{\arraystretch}{1.2}
	\caption{Ablation study on two granularities}
	\vspace{-6pt}
	\resizebox{0.92\linewidth}{!}{
	\begin{tabular}{c|c|c|cccc|c}
		\toprule
		FM &SM  & SFRM  & \multicolumn{1}{c}{Deepglobe} & \multicolumn{1}{c}{ISIC} & \multicolumn{1}{c}{Chest X-ray} & \multicolumn{1}{c|}{FSS-1000} & \multicolumn{1}{c}{Average} \\
		\midrule
		\multicolumn{1}{c|}{} & \multicolumn{1}{c|}{} & & 49.8& 	68.1& 	78.4& 	75.9& 	68.1 \\
		\checkmark      &     &&49.2& 67.6	    &82.0	&79.8	&69.7\\
		     & \checkmark &&50.3&	69.0	&\textbf{82.6}	&80.4	&70.6\\
		\checkmark     &      &  \checkmark&50.3	&68.4	&82.2	&	81.0	&	70.5 \\
		\rowcolor{gray!20}
		  & \checkmark     & \checkmark&  \textbf{51.8} & \textbf{70.2} & 82.3 & \textbf{81.6}  & \textbf{71.5} \\
		\checkmark     & \checkmark     &\checkmark  &49.5	&66.2	&79.4	&81.3	&69.1 \\
		\bottomrule
	\end{tabular}}%
	\vspace{-5pt}
	\label{tab4}%
\end{table}%
\\\textbf{Comparison at Two Granularities.}\hspace{0.5em}
Table~\ref{tab4} compares \textit{fragment} and \textit{semantic} granularity for correspondence construction in CD-FSS.
FM denotes disjoint fragments obtained by index-guided decomposition of the initial SAM masks, whereas SM denotes coherent semantic entities aggregated by SMAM.
Starting from the same baseline (68.1\%), incorporating FM or SM improves mIoU to 69.7\% (\(+1.6\%\)) and 70.6\% (\(+2.5\%\)), respectively, suggesting that semantic granularity provides a more suitable unit for cross-domain correspondence than overly fine fragments.
A similar trend holds with refinement: SM+SFRM achieves the best performance (71.5\%), while FM+SFRM yields a smaller gain (70.5\%).
Notably, combining FM and SM degrades performance (69.1\% vs. 71.5\%), indicating that mixing cues across granularities can introduce redundant and locally unstable correspondences under domain shift.
Overall, fewer but semantically coherent entities are more effective than many fine-grained fragments for robust cross-domain matching.
\begin{table}[t]
	\belowrulesep=0pt
	\aboverulesep=0pt
	\centering \scriptsize
	\setlength{\tabcolsep}{2.5pt}
	\renewcommand{\arraystretch}{1.5}
	\caption{Ablation study on different components in SFRM.}
	\vspace{-6pt}
	\resizebox{0.92\linewidth}{!}{
	\begin{tabular}{c|c|c|cccc|c}
		\toprule
		${P}^{rep}_{s}$ &${P}^{rep}_{q}$& Atten  & \multicolumn{1}{c}{Deepglobe} & \multicolumn{1}{c}{ISIC} & \multicolumn{1}{c}{Chest X-ray} & \multicolumn{1}{c|}{FSS-1000} & \multicolumn{1}{c}{Average} \\
		\midrule
		\checkmark      &     &&50.3&	69.0	&\textbf{82.6}	&80.4	&70.6\\
		\checkmark& \checkmark &&51.4	&68.9	&81.9	&81.2	&70.9\\
		\checkmark     &      &  \checkmark&50.9	&	69.8&	82.4	&80.7	&	71.0 \\
		\rowcolor{gray!20}
		\checkmark     & \checkmark     &\checkmark &  \textbf{51.8} & \textbf{70.2} & 82.3 & \textbf{81.6}  & \textbf{71.5} \\
		\bottomrule
	\end{tabular}}%
	\vspace{-8pt}
	\label{tab5}%
\end{table}%
\\\textbf{Component-wise Ablation of SFRM.}\hspace{0.5em} Table~\ref{tab5} shows the impact of the main components within SFRM, namely the representative prototypes ($P^{rep}_{s}$ and $P^{rep}_{q}$) and the self-attention structure (Atten). Following previous works~\cite{li2025dual,peng2025sam,fan2022self,nie2024cross}, the baseline only applies the representative support prototype $P^{rep}_{s}$ as the guidance for SSP, yielding an average mIoU of 70.6\%. Then, we sequentially embed $P^{rep}_{q}$ and Atten into the baseline to mitigate intra-class diversity and semantic isolation in CD-FSS, improving the average mIoU to 70.9\% ($+0.3\%$) and 71.0\% ($+0.4\%$), respectively. Finally, when both $P^{rep}_{q}$ and Atten are employed, the performance further improves to 71.5\% ($+0.9\%$ over the baseline). These results indicate that alleviating intra-class diversity and explicitly modeling semantic context effectively enhance the domain robustness of the model across different datasets.

\hspace{-10pt}\textbf{Residual Mask.}\hspace{0.5em}
Table~\ref{tab6} evaluates the effect of introducing the residual mask into the initial mask set.
The residual mask captures pixels \emph{uncovered} by the vanilla SAM masks, thereby complementing $SAM(I)$ to form full-image initial masks (cf. Table~\ref{tab1}).
Compared with using only SAM masks, adding the residual mask improves the average mIoU from 70.6\% to 71.5\% (\(+0.9\%\)).
This gain suggests that explicitly covering uncovered regions reduces missing target-related content and provides more complete cues for semantic-level aggregation, which further benefits subsequent contextual refinement and stabilizes cross-domain correspondence.

\begin{table}[t]
	\belowrulesep=0pt
	\aboverulesep=0pt
	\centering \scriptsize
	\setlength{\tabcolsep}{2.5pt}
	\renewcommand{\arraystretch}{1.2}
	\caption{Ablation study on residual mask in initial masks.}
	\vspace{-6pt}
	\resizebox{0.95\linewidth}{!}{
	\begin{tabular}{c|cccc|c}
		\toprule
		Residual Mask  & \multicolumn{1}{c}{Deepglobe} & \multicolumn{1}{c}{ISIC} & \multicolumn{1}{c}{Chest X-ray} & \multicolumn{1}{c|}{FSS-1000} & \multicolumn{1}{c}{Average} \\
		\midrule
		 &   50.5  & 68.7& 	82.2			& 80.9		& 70.6\\
		\rowcolor{gray!20}
		\checkmark   &  \textbf{51.8} & \textbf{70.2} & \textbf{82.3} & \textbf{81.6}  & \textbf{71.5} \\
		\bottomrule
	\end{tabular}}%
	\vspace{-5pt}
	\label{tab6}%
\end{table}%
\begin{table}[t]
	\belowrulesep=0pt
	\aboverulesep=0pt
	\centering \tiny
	\setlength{\tabcolsep}{2.5pt}
	\renewcommand{\arraystretch}{1.2}
	\caption{Ablation study of model computational efficiency. 
		The adaptive point selection (APS) module proposed in~\cite{peng2025sam} is applied only at test time to refine segmentation predictions. 
		SARNet* denotes our model without APS during testing.}
			\vspace{-6pt}
	\resizebox{0.93\linewidth}{!}{
		\begin{tabular}{c|ccc|c}
			\toprule
			Methods & Params (M) & FLOPs (G) & FPS (frames/s) & mIoU  \\
			\hline
			\multicolumn{5}{c}{Without APS~\cite{peng2025sam}}\\
			\hline
			IFA~\cite{nie2024cross}(CVPR'24) &\textbf{8.7} &  \textbf{56.1}& \textbf{53.9} & 67.8 \\
			\rowcolor{gray!20}
			SARNet* (ours) & 9.7 &56.2 & 27.6 & \textbf{71.5} \\
			\hline
			\multicolumn{5}{c}{With APS~\cite{peng2025sam}}\\
			\hline
			GPRN~\cite{peng2025sam}(AAAI'25)&100.5   &428.4 & \textbf{8.9} & 71.7 \\
			\rowcolor{gray!20}
			SARNet (ours) & \textbf{100.2} & \textbf{428.3} & 8.1 & \textbf{72.8} \\
			\bottomrule
	\end{tabular}}%
	\vspace{-8pt}
	\label{tab8}%
\end{table}

\hspace{-10pt}\textbf{Computational Efficiency.}\hspace{0.5em}
Table~\ref{tab8} reports the computational cost (Params/FLOPs/FPS) and mIoU of representative CD-FSS methods. 
Following~\cite{peng2025sam,li2024mask}, we pre-generate and cache SAM masks for all images, and apply APS~\cite{peng2025sam} only at test time when enabled.
Without APS, SARNet* achieves 71.5\% mIoU with 9.7M parameters and 56.2G FLOPs. Compared to IFA, SARNet* has comparable complexity (9.7M vs. 8.7M; 56.2G vs. 56.1G) but delivers a clear accuracy gain (+3.7 mIoU), indicating that our semantic-level correspondence modeling improves performance without substantially increasing training-time computation.
With APS, SARNet reaches 72.8\% mIoU and outperforms the prior SOTA GPRN~\cite{peng2025sam} (72.8\% vs. 71.7\%) under similar parameters/FLOPs (100.2M/428.3G vs. 100.5M/428.4G). 
Notably, both methods use SAM masks, but differ in correspondence granularity (fragment vs.\ semantic), which accounts for SARNet's accuracy gain at comparable complexity.
Overall, SARNet provides a favorable accuracy--efficiency trade-off in both settings, while its gains are orthogonal to the test-time APS refinement.
\section{Conclusion}
\label{sec:conclusion}
\hspace{1em}In this paper, we revisit cross-domain few-shot segmentation from the perspective of \emph{correspondence granularity selection}. We show that constructing support--query correspondences at overly coarse granularity is prone to domain bias, while overly fine fragment-level cues tend to introduce redundant and noisy local correspondences under domain shift. Motivated by this dilemma, we propose a Semantic-aware Aggregation and Refinement Network (SARNet) to perform \emph{semantic-level} correspondence modeling in CD-FSS. Specifically, SARNet aggregates initial SAM-derived cues into semantically coherent entities and further refines them by modeling global context and inter-semantic relationships, yielding more transferable and stable correspondences across domains. Extensive experiments on four cross-domain benchmarks demonstrate that SARNet achieves state-of-the-art performance. In future work, we will extend semantic-level correspondence modeling to other cross-domain few-shot tasks and explore broader forms of granularity-adaptive correspondence learning.

\begin{acks}
This research work is supported by National Natural Science Foundation of China under Grant (62576089, 62522602, 62272231), Basic Research Program of Jiangsu under Grant (BK20250073), the Fundamental Research Funds for the Central Universities (2242026K30023, 4009002401, 2242025K30024), and the Big Data Computing Center of Southeast University.
\end{acks}

\bibliographystyle{ACM-Reference-Format}
\bibliography{sample-base}
\end{document}